\RequirePackage{letltxmacro}
\documentclass[pdflatex,sn-mathphys]{sn-jnl}

\jyear{2026}%

\usepackage[T5]{fontenc}
\usepackage[utf8]{inputenc}
\usepackage{booktabs}
\usepackage{float}
\usepackage{graphicx}
\usepackage{amsmath}
\usepackage{amssymb}
\usepackage[dvipsnames,table]{xcolor}
\IfFileExists{vietnamese.ldf}{\usepackage[vietnamese,english]{babel}}{\usepackage[english]{babel}}
\usepackage{array}
\usepackage{enumitem}
\usepackage{framed}

\usepackage{tabularx}

\newcommand{\lSup}{\textsc{Supported}}
\newcommand{\lRef}{\textsc{Refuted}}
\newcommand{\lNEI}{\textsc{NEI}}

\makeatletter
\def\ps@headings{%
    \def\@oddfoot{\hfill}%
    \let\@evenfoot\@oddfoot%
    \def\@evenhead{\vbox to 0pt{\vspace*{-39pt}\hbox to \hsize{\hfill}}\par\hspace*{-\textwidth}\hbox to \hsize{\headerfont\thepage\qquad\rightmark\hfill}}%
    \def\@oddhead{\vbox to 0pt{\vspace*{-39pt}\hbox to \hsize{\hfill}}\par\hspace*{-\textwidth}\hbox to \hsize{\headerfont\hfill\leftmark\qquad\thepage}}%
    \let\@mkboth\markboth}%
\def\ps@titlepage{%
    \let\@oddhead\@empty\let\@evenhead\@empty%
    \def\@oddfoot{\vbox to 18pt{\vfill\reset@font\rmfamily\hfil\thepage\hfil}}%
    \def\@evenfoot{}}%
\makeatother
\begin{document}

\title[Tran et al.]{The Devil Is in the Digits: Verifying Vietnamese Financial Claims with ViFinFactCheck}

\author[1,2]{\fnm{Tung Minh} \sur{Tran}}\email{22521622@gm.uit.edu.vn}
\author*[1,2]{\fnm{Tin} \sur{Van Huynh}}\email{tinhv@uit.edu.vn}
\author[1,2]{\fnm{Kiet} \sur{Van Nguyen}}\email{kietnv@uit.edu.vn}
\author[1,2]{\fnm{Ngan} \sur{Luu-Thuy Nguyen}}\email{ngannlt@uit.edu.vn}

\affil[1]{\orgname{University of Information Technology, Ho Chi Minh City, Vietnam}}
\affil[2]{\orgname{Vietnam National University, Ho Chi Minh City, Vietnam}}

\abstract{False claims about interest rates, growth figures, or listed companies can cause real economic harm, yet evidence-based verification of Vietnamese financial claims remains largely unstudied. We introduce ViFinFactCheck, a benchmark of 10,034 claim--evidence pairs labeled \lSup, \lRef, or \lNEI, with evidence from Vietnamese financial news and official statistical and monetary publications. Claims are produced by label-controlled LLM generation, re-labeled blind by a second LLM, and adjudicated by a human; two blind annotators of 200 test pairs agree at 89.0\% (Cohen's $\kappa = 0.84$). We benchmark nine fine-tuned encoders over three seeds, five prompted LLMs, a reasoning LLM, and an open-corpus retrieval-augmented pipeline. With gold evidence, the test split is close to saturated: the strongest encoders reach 92.7--93.6\% accuracy, prompted LLMs 92.9--95.2\%, and reasoning does not help. A claim-only model reaches 77\%, and on the 219 items it misclassifies, encoders drop to 67--81\% while the three LLMs that took no part in construction keep 84--87\%. On 286 double-annotated, naturally occurring claims, macro-F1 falls to 54--58 for encoders and 61--76 for LLMs, so scores on generated claims do not carry over to real ones. Retrieving evidence from the corpus costs 7--13 accuracy points, \lNEI\ is the hardest class, and dense retrieval alone outperforms fusion and reranking. The LLM used for label verification scores highest largely by reproducing its own annotations, and a composite reliability score does not outperform verbalized confidence for selective prediction.}


\maketitle

%% =====================================================================
\section{Introduction}\label{sec:intro}

Financial misinformation has direct economic consequences. A false claim about policy rates can unsettle bond markets, a misreported growth figure can mislead investment decisions, and a rumor about a listed company can move its share price. Verifying such claims requires more than topical relevance: a claim and its evidence can be lexically almost identical and still disagree on the one number, date, or institution that matters (Fig.~\ref{fig:example}). Automated claim verification, the task of deciding whether a piece of evidence supports, refutes, or does not address a claim \cite{thorne-etal-2018-fever}, is therefore a natural tool for assisting financial journalists, regulators, and investors.

For Vietnamese, automated verification of this kind is largely unstudied. ViFactCheck \cite{tran2025vifactcheck} and ViWikiFC \cite{le2024viwikifc} draw evidence from general news and Wikipedia, and ViNumFCR \cite{luong2025vinumfcr} targets numerical claims from social media. None pairs claims with evidence from financial outlets and official bodies such as the National Statistics Office (NSO) and the State Bank of Vietnam (SBV). English financial benchmarks such as Fin-Fact \cite{rangapur2023finfact} and FinDVer \cite{zhao-etal-2024-findver} do not transfer to Vietnamese sources, terminology, or reporting conventions, for example the use of comma decimals, \textit{tỷ đồng} (billion VND) as the default monetary unit, and the frequent pairing of official figures with journalistic interpretation.

We introduce \textbf{ViFinFactCheck}, a benchmark for this setting. Its main split is built by \emph{label-controlled generation}: for each evidence passage, a large language model (LLM) writes one claim per target label using controlled perturbations (numeric, entity/temporal, and relational substitutions for \lRef; scope and causal extensions for \lNEI). The labels are then re-checked blind by a second LLM, and conflicts are adjudicated by a human. Label control yields balanced, precisely targeted examples, but synthetic claims may not reflect how financial claims are phrased in the wild, and the generator may favor its own outputs at evaluation time \cite{panickssery2024llm}. We therefore (i) re-annotate a random test sample blindly, (ii) evaluate LLMs that took no part in construction, and (iii) run claim-only diagnostics for annotation artifacts \cite{gururangan-etal-2018-annotation,poliak-etal-2018-hypothesis}.

% \begin{figure}[H]
% \centering
% \fbox{\parbox{0.92\textwidth}{
% \textbf{Evidence (NSO):} Vietnam's 2024 GDP growth reached 7.09\%, exceeding the 6--6.5\% target.\\[3pt]
% \textbf{Claim A:} Vietnam's GDP grew by 5.2\% in 2024.\hfill\lRef\\
% \textbf{Claim B:} Vietnam's GDP grew by 7.09\% in 2024, driven mainly by the recovery of real estate.\hfill\lNEI
% }}
% \caption{Illustrative examples (translated). Claim~A changes one figure; Claim~B keeps every figure correct but adds a causal clause that the evidence does not address.}
% \label{fig:example}
% \end{figure}

\begin{figure}[H]
\centering
\small
\renewcommand{\arraystretch}{1.35}
\begin{tabularx}{0.96\textwidth}{@{} >{\bfseries}l X r @{}}
    \toprule
    \rowcolor{gray!10}
    \multicolumn{3}{@{}p{\dimexpr0.96\textwidth-2\tabcolsep\relax}@{}}{%
        \textbf{Evidence (NSO):} Vietnam's 2024 GDP growth reached \textbf{7.09\%}, exceeding the 6--6.5\% target.%
    } \\
    \midrule
    Claim A & Vietnam's GDP grew by \textcolor{green!45!black}{\textbf{7.09\%}} in 2024, \textcolor{green!45!black}{\emph{surpassing the government's target}}. & \lSup \\
    Claim B & Vietnam's GDP grew by \textcolor{red!70!black}{\textbf{5.2\%}} in 2024. & \lRef \\
    Claim C & Vietnam's GDP grew by 7.09\% in 2024, \textcolor{orange!75!black}{\emph{driven mainly by the recovery of real estate}}. & \lNEI \\
    \bottomrule
\end{tabularx}
\caption{Illustrative examples (translated). Claim~A paraphrases the evidence; Claim~B changes one figure; Claim~C keeps every figure correct but adds a causal clause that the evidence does not address.}
\label{fig:example}
\end{figure}

We organize the study around four research questions:
\begin{itemize}[leftmargin=*,itemsep=2pt,topsep=3pt]
\item \textbf{RQ1.} How well do fine-tuned encoders and prompted LLMs verify Vietnamese financial claims when the gold evidence is given?
\item \textbf{RQ2.} To what extent can the labels be predicted from the claim alone, and how do models behave on the items where this is not possible?
\item \textbf{RQ3.} Are the LLMs that took part in constructing the benchmark advantaged when evaluated on it?
\item \textbf{RQ4.} How much accuracy is lost when evidence must be retrieved from an open corpus, and can the system tell which of its verdicts are unreliable?
\end{itemize}

Our contributions are:
\begin{enumerate}[leftmargin=*,itemsep=2pt,topsep=3pt]
\item \textbf{A Vietnamese financial claim-verification benchmark}: 10,034 label-controlled claim--evidence pairs over 17 topics from six sources, with an explicit numeric labeling convention and two blind human re-annotations, one by an author and one by an external annotator with a finance background, that estimate label quality (Section~\ref{sec:dataset}).
\item \textbf{A controlled evaluation}: nine fine-tuned encoders over three seeds with significance testing, five LLMs under two prompts plus a prompt ablation, including three construction-independent open-weight models, a reasoning LLM, a claim-only diagnostic with a hard subset showing that fine-tuned encoders exploit generation artifacts, and a double-annotated set of 286 naturally occurring claims on which all models lose 17--40 macro-F1 points (Section~\ref{sec:results}).
\item \textbf{An analysis of pipeline models}: we show that the LLM used for label verification scores highest by reproducing its own construction-time labels, whereas the claim generator shows no measurable advantage (Section~\ref{sec:pipeline}).
\item \textbf{An open-corpus baseline with negative results}: retrieval costs 7--13 points; fusion and an mMARCO reranker do not improve over dense retrieval; and a composite reliability score does not beat verbalized confidence for selective prediction (Section~\ref{sec:rag}).
\end{enumerate}

\begin{figure}[t]
\centering
\includegraphics[width=\textwidth]{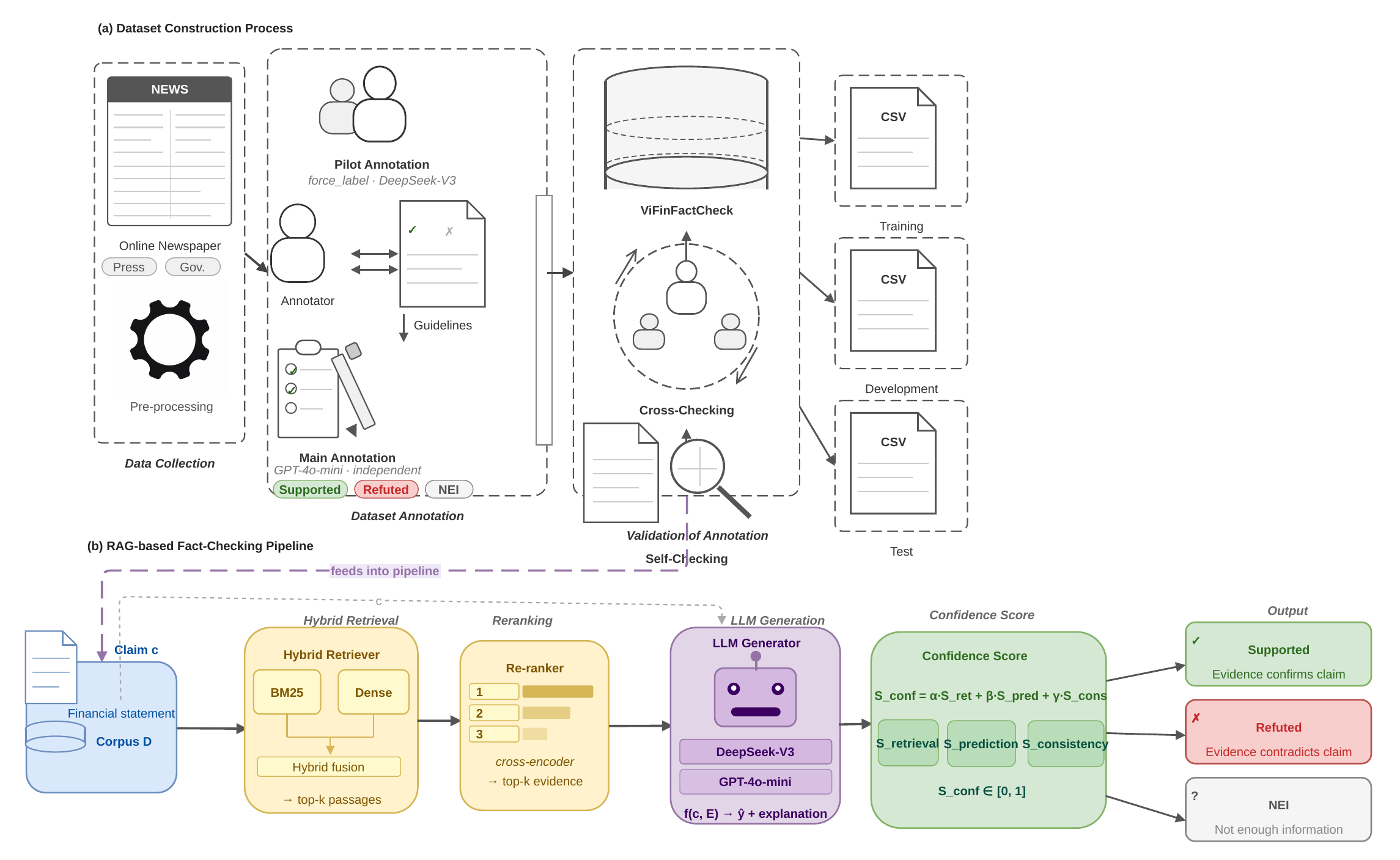}
\caption{Overview of ViFinFactCheck. (a) Dataset construction: articles from news outlets and official bodies are pre-processed, claims are generated per target label by DeepSeek-V3, re-labeled blind by GPT-4o-mini, cross-checked, and split into training, development, and test sets. (b) Open-corpus fact-checking pipeline: hybrid retrieval, cross-encoder reranking, LLM verdict with explanation, and a composite reliability score.}
\label{fig:system}
\end{figure}

Fig.~\ref{fig:system} gives an overview of the two parts of this work: the construction of the dataset and the open-corpus verification pipeline used as an end-to-end baseline.

The remainder of the paper is organized as follows. Section~\ref{sec:related} reviews related work. Section~\ref{sec:dataset} describes the construction and analysis of ViFinFactCheck. Section~\ref{sec:setup} presents the experimental setup, Section~\ref{sec:results} the results with gold evidence, and Section~\ref{sec:rag} the open-corpus experiments. Section~\ref{sec:conclusion} concludes and discusses the implications, and a Limitations section follows.

%% =====================================================================
\section{Related Work}\label{sec:related}

\subsection{Claim verification datasets}
Evidence-based claim verification was popularized by FEVER \cite{thorne-etal-2018-fever}, which contains about 185K claims written by annotators who altered sentences from Wikipedia and labeled them \lSup, \lRef, or \lNEI\ against Wikipedia evidence. FEVER established both the three-way label scheme that we adopt and the decomposition of the task into evidence retrieval and verdict prediction. Its construction, however, made the claims easy to produce at scale but also left lexical cues in them, so that a model can often guess the label without reading the evidence \cite{schuster-etal-2019-towards} (Section~\ref{sec:rw-artifacts}). VitaminC \cite{schuster-etal-2021-get} addresses this problem directly: it builds more than 400K contrastive pairs from Wikipedia revisions in which a small edit to the evidence flips the verdict, so that the same claim can be supported by one version of a sentence and refuted by another. Models trained on such pairs must attend to the evidence rather than to the claim alone. VitaminC is the closest dataset to our construction. Our label-controlled perturbations apply the same contrastive idea from the claim side, with edits targeted at financial content: figures, reporting periods, institutions, and comparative relations.

Synthetic claims of this kind are controlled and balanced but may not resemble claims that circulate in practice. MultiFC \cite{augenstein-etal-2019-multifc} therefore collected about 35K real claims from 26 fact-checking websites, together with web snippets retrieved for each claim, and showed that labels and claim styles vary widely across sources. AVeriTeC \cite{schlichtkrull2023averitec} pairs real-world claims checked by fact-checking organizations with evidence retrieved from the web, and QuanTemp \cite{venktesh2024quantemp} focuses on real numerical claims, covering comparative, statistical, interval, and temporal aspects. QuanTemp is the closest to our focus on figures, but it is English and draws its claims from fact-checking organizations, whereas our claims are generated from, and verified against, Vietnamese financial reporting. The tension between controlled synthetic claims and realistic but noisy natural claims runs through this literature; we keep the controlled split as the main benchmark and measure the gap to real claims directly with a set of naturally occurring claims (Section~\ref{sec:real}).

\subsection{Financial verification and reasoning}
Financial text has distinctive vocabulary, conventions, and reasoning demands. FLUE \cite{shah-etal-2022-flue} assembles a suite of financial language-understanding tasks and shows that models pre-trained on financial text outperform general-domain models on them, which suggests that domain resources matter. For numerical reasoning, FinQA \cite{chen-etal-2021-finqa} asks expert-written questions over earnings reports whose answers require multi-step arithmetic programs over text and tables. FinQA, however, is a question-answering task: the model computes an answer instead of judging whether a stated claim agrees with the evidence, and it does not involve the \lNEI\ decision that is central to verification.

Financial claim verification proper is more recent. Fin-Fact \cite{rangapur2023finfact} collects English financial claims from fact-checking websites, with explanations written by the fact-checkers and multimodal evidence, and evaluates both verdict prediction and explanation generation. FinDVer \cite{zhao-etal-2024-findver} verifies claims against long, hybrid text--table financial reports; its main difficulty is locating and combining information spread across a long document, and it groups claims by whether they require information extraction, numerical reasoning, or domain knowledge. TSVer \cite{strong-vlachos-2025-tsver} verifies claims against time-series evidence, such as the trajectory of an economic indicator over several periods. All of these benchmarks are English and mostly draw on corporate filings, international statistics, or fact-checking websites. ViFinFactCheck instead covers Vietnamese macroeconomic, monetary, and market reporting with short prose evidence from news outlets and official bodies. Its difficulty lies less in document length or arithmetic than in exact agreement on figures, periods, and institutions between two short texts that are otherwise nearly identical. Extending it to tabular and time-series evidence, as in FinDVer and TSVer, is left for future work.

\subsection{Vietnamese fact-checking and NLI}
Evidence-based verification in Vietnamese is recent. ViNLI \cite{huynh-etal-2022-vinli} is an open-domain natural language inference (NLI) corpus built from Vietnamese news; NLI is closely related to verification, since \lSup, \lRef, and \lNEI\ correspond to entailment, contradiction, and neutrality. ViFactCheck \cite{tran2025vifactcheck} provides 7,232 claim--evidence pairs drawn from Vietnamese online news across 12 topics, and ViWikiFC \cite{le2024viwikifc} provides about 20K claims written from Vietnamese Wikipedia sentences, following the FEVER procedure, together with experiments on both evidence retrieval and verdict prediction. ViNumFCR \cite{luong2025vinumfcr} is the closest Vietnamese resource to ours in focus: it addresses claims that require numerical reasoning over social-media news. Tran et al.~\cite{tran2025bertvifact} show that fine-tuned multilingual and Vietnamese encoders are strong baselines for Vietnamese fact verification. Vietnamese-specific encoders such as PhoBERT \cite{nguyen-tuan-nguyen-2020-phobert} and CafeBERT \cite{do-etal-2024-vlue} are the usual backbones for these tasks, and we evaluate both alongside multilingual models. None of these resources targets the financial domain, uses evidence from official statistical and monetary sources, or examines how much of the task can be solved from the claim alone. Table~\ref{tab:compare} compares ViFinFactCheck with related datasets.

\begin{table}[t]
\caption{Comparison with related claim-verification datasets.}
\label{tab:compare}
\centering
\begin{tabular}{lcccl}
\toprule
\textbf{Dataset} & \textbf{Language} & \textbf{Domain} & \textbf{Size} & \textbf{Evidence source}\\
\midrule
FEVER \cite{thorne-etal-2018-fever} & En & General & 185K & Wikipedia\\
MultiFC \cite{augenstein-etal-2019-multifc} & En & General & 35K & Fact-checking sites\\
VitaminC \cite{schuster-etal-2021-get} & En & General & 400K+ & Wikipedia revisions\\
AVeriTeC \cite{schlichtkrull2023averitec} & En & General & 4.6K & Web\\
QuanTemp \cite{venktesh2024quantemp} & En & Numerical & 15K & Web\\
Fin-Fact \cite{rangapur2023finfact} & En & Finance & 3.4K & Fact-checking sites\\
FinDVer \cite{zhao-etal-2024-findver} & En & Finance & 2.4K & Financial reports\\
ViFactCheck \cite{tran2025vifactcheck} & Vi & General & 7.2K & News\\
ViWikiFC \cite{le2024viwikifc} & Vi & General & 20K & Wikipedia\\
ViNumFCR \cite{luong2025vinumfcr} & Vi & Numerical & 10K+ & News\\
\midrule
\textbf{ViFinFactCheck} (ours) & Vi & Finance & 10K & News, official publications\\
\bottomrule
\end{tabular}
\end{table}

\subsection{LLMs for fact-checking}
Large language models can verify claims directly when given evidence, and their zero-shot ability makes them attractive for languages and domains with little labeled data. Whether they replace fine-tuned models is less clear. Setty \cite{setty2024surprising} finds that fine-tuned transformers outperform GPT-4 and other LLMs on claim detection and veracity prediction in a multilingual setting, while LLMs are more useful for generative steps such as decomposing claims into questions for evidence retrieval. Bucher and Martini \cite{bucher2024fine} reach a similar conclusion across text-classification tasks, and Lee et al.~\cite{lee2026long} show that fine-tuned encoders outperform zero-shot LLMs on classifying responses to misinformation. These studies compare models on in-distribution test sets, where fine-tuned models benefit from training data that resembles the test data. Our results add a nuance: on the generated split, fine-tuned encoders match prompted LLMs, but on the hard subset and on naturally occurring claims, where shortcuts learned from the training data no longer apply, LLMs lose less than encoders, although only some of these differences are statistically reliable (Sections~\ref{sec:hard} and~\ref{sec:real}). We also use LLMs in the construction of the benchmark itself, which raises the questions discussed next.

\subsection{Synthetic data, artifacts, and self-preference}\label{sec:rw-artifacts}
Language models have long been used to generate or augment labeled data \cite{anaby-tavor2020not}, and LLM generation is now a common way to build datasets quickly for low-resource settings. Such data inherits the biases of its construction. Crowdsourced NLI datasets such as SNLI and MultiNLI \cite{bowman-etal-2015-large,williams-etal-2018-broad} contain surface cues, for example negation words in contradictions, that let a model predict the label from the hypothesis alone well above chance \cite{gururangan-etal-2018-annotation,poliak-etal-2018-hypothesis}. These studies introduced the hypothesis-only baseline as a diagnostic and showed that the examples such a baseline gets wrong form a harder subset on which full models perform much worse. Fact verification is no exception: on FEVER, a claim-only BERT reaches 61.7\% against a majority baseline of 33.3\%, and FEVER-trained models degrade on a symmetric test set that removes these cues \cite{schuster-etal-2019-towards}. We follow this line directly, with claim-only models and a hard subset derived from their errors (Sections~\ref{sec:artifacts} and~\ref{sec:hard}).

A second concern is specific to LLM-built benchmarks. LLMs can recognize their own generations and tend to rate them more favorably than texts written by others or by humans \cite{panickssery2024llm}. When the same model that wrote or labeled the data is later evaluated on it, its score may reflect agreement with itself rather than verification ability. Both concerns apply to our construction, in which one LLM generates the claims and another verifies the labels. We test for them explicitly by comparing the two construction models with three independent ones (Section~\ref{sec:pipeline}).

\subsection{Retrieval and uncertainty}
Our open-corpus baseline uses standard retrieval-augmented components \cite{lewis2020rag}. Sparse retrieval with BM25 \cite{robertson2009bm25} matches exact terms, which suits the figures and named entities in financial claims; dense passage retrieval \cite{karpukhin-etal-2020-dense} encodes claims and passages into a shared vector space and captures paraphrases; hybrid methods combine the two scores \cite{luan-etal-2021-sparse}; and cross-encoder reranking \cite{nogueira2019passage} reads the query and each candidate passage jointly to reorder a short list. These components are usually trained and evaluated for topical relevance, which may not match the needs of verification, where only the passage that reports a specific figure for a specific period is useful (Section~\ref{sec:rag}).

For uncertainty, the confidence scores of neural classifiers are often miscalibrated \cite{guo2017calibration}. For LLMs, confidence can be elicited directly as a verbalized score \cite{tian-etal-2023-just,xiong2024can} or estimated from the agreement between several samples or models \cite{kadavath2022language}. We treat confidence as a selective-prediction problem \cite{geifman2017selective}: the question is not whether the scores are well calibrated in absolute terms, but whether they rank correct verdicts above incorrect ones well enough to route the least reliable verdicts to human review.

%% =====================================================================
\section{The ViFinFactCheck Benchmark}\label{sec:dataset}

\subsection{Task definition}\label{sec:task}
Given a claim $c$ and evidence $E$, a system predicts $y \in \{\lSup, \lRef, \lNEI\}$. In the \emph{gold-evidence} setting, $E$ is the passage paired with $c$. In the \emph{open-corpus} setting (Section~\ref{sec:rag}), the system retrieves $E$ from the full corpus. Labels are defined relative to the paired passage: \lNEI\ means that this passage neither entails nor contradicts the claim, not that the claim is unverifiable in general. We return to the consequences of this definition for open-corpus evaluation in Section~\ref{sec:openNEI}.

\paragraph{Domain characteristics.}
Three properties distinguish financial claim verification from open-domain verification such as FEVER or ViFactCheck. First, numerical precision is decisive: ``7\%'' and ``7.09\%'' can lead to different labels, although their embeddings are nearly identical. Second, claims are dense in named entities (the SBV, VN-Index, Q4/2024), which must be matched exactly against the evidence rather than recalled from parametric knowledge. Third, \lNEI\ often arises because a claim is more specific or more recent than the evidence, not because the underlying fact does not exist.

\paragraph{Numeric convention.}
Because numerical agreement drives many labels, we make the convention explicit (the full guideline is given in Appendix~\ref{app:guidelines}). A figure in the claim agrees with the evidence if it is equal to it or is a rounding of it that the claim marks as approximate (e.g., ``about 7\%'' for 7.09\%). An unhedged figure that differs beyond rounding is a contradiction. Percent and percentage-point changes are not interchangeable, and ranges agree only when the evidence value lies inside them. \lRef\ numeric substitutions in our generation procedure change values well beyond rounding (e.g., 7.09\%\,$\rightarrow$\,5.2\%).

\begin{figure}[t]
\centering
\includegraphics[width=\textwidth]{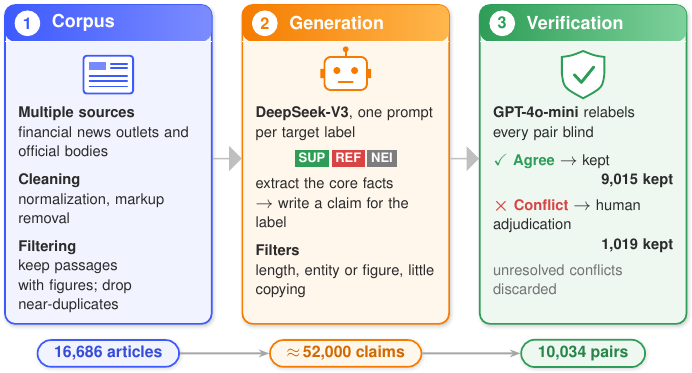}
\caption{Construction of the main split: label-controlled generation, blind re-labeling, and human adjudication of conflicts.}
\label{fig:construction}
\end{figure}

\subsection{Corpus}
We collected 16,686 articles from six Vietnamese sources: four news outlets (CafeF, VnExpress, Tuoi Tre, and Cafebiz) and two official bodies, the NSO and the SBV, which publish national statistics and monetary policy. Sources were chosen by three criteria: (i) authority, since the NSO and the SBV are the bodies that publish official GDP, inflation, and policy-rate figures; (ii) diversity of style, from journalistic reporting to structured official releases; and (iii) coverage of the main financial topics, namely monetary policy (interest rates, exchange rates, money supply), macroeconomic indicators (GDP, inflation, unemployment), the stock market (VN-Index, trading), and corporate finance (revenue, profit, capitalization). Articles were collected by automated web scraping. Texts were normalized to Unicode NFC and stripped of advertisements and markup. Articles were segmented into passages, and we kept only passages containing at least one quantitative statement (a growth rate, monetary value, or index such as GDP, CPI, or VN-Index) or a named financial institution, which removes opinion pieces and unsupported forecasts. To reduce leakage, articles with embedding cosine similarity above 0.9 were deduplicated, keeping the earliest. CafeF, the largest dedicated financial outlet, contributes most articles. Article dates are not stored for every source; for CafeF, dates parsed from article URLs range from July 2025 to February 2026, with 90\% of articles published between October 2025 and February 2026.

\subsection{Label-controlled claim generation}
Free-form generation followed by labeling produces mostly faithful paraphrases and hence a \lSup-heavy label distribution. We instead fix the target label first (Fig.~\ref{fig:construction}): each evidence passage is sent to DeepSeek-V3 \cite{deepseekai2024v3} three times, once per label-specific prompt. About 52,000 claims were generated in this way; automatic filtering, cross-model label verification, and human adjudication (Section~\ref{sec:labels}) retained 10,034, which come from distinct source articles. The model first extracts the passage's core facts (main entity, central figure, and relation such as increase/decrease or exceeded/missed), keeping only directly checkable content, and then writes a claim for the target label: a paraphrase that preserves every figure and entity for \lSup, exactly one altered detail for \lRef, and added unaddressed content for \lNEI. Generated claims must be 10--120 words long, contain at least one entity or figure, and copy no more than five consecutive words from the evidence; failing claims are regenerated.

\lRef\ claims use three perturbations: (1) \emph{numeric substitution} with a plausible value of the same order of magnitude, so that the claim cannot be rejected from world knowledge alone; (2) \emph{entity/temporal substitution} (e.g., 2024\,$\rightarrow$\,2023; SBV\,$\rightarrow$\,Ministry of Finance); and (3) \emph{relational inversion} (``exceeded''\,$\rightarrow$\,``fell short of''). Explicit negation is used sparingly to avoid the negation cue documented in NLI data \cite{gururangan-etal-2018-annotation}.

\lNEI\ claims use three extensions: (1) \emph{scope narrowing} to a detail the evidence does not cover (national GDP\,$\rightarrow$\,GDP of a specific region); (2) \emph{out-of-scope shift} of period or subject (Q4/2024\,$\rightarrow$\,Q1/2025); and (3) \emph{information-preserving extension}, which keeps every figure correct but adds an unsupported causal or comparative clause (Fig.~\ref{fig:example}, Claim~C). The last type needed the most prompt iterations and mirrors a common pattern in financial reporting, where correct figures are paired with unverified explanations. Each claim is also tagged with one of five claim types (Comparison, Temporal, Statistical, Causal, Other) by rule-based keyword matching.

\paragraph{Quality control.}
Before each pipeline stage was scaled up, two of the authors checked a 200-sample batch, and prompts were revised until more than 95\% of outputs met the stage's criterion. Table~\ref{tab:qc} lists the number of revision rounds and the success rates before and after revision. \lNEI\ generation required the most iterations, consistent with its being the hardest label to produce precisely.

\begin{table}[t]
\caption{Quality control: prompt-revision iterations and success rate (\%) on 200-sample checks by two authors.}
\label{tab:qc}
\centering
\begin{tabular}{lccc}
\toprule
\textbf{Step} & \textbf{Iterations} & \textbf{Initial} & \textbf{Final}\\
\midrule
\lSup\ generation & 5 & 64.5 & 97.2\\
\lRef\ generation & 6 & 61.8 & 96.8\\
\lNEI\ generation & 7 & 58.3 & 95.6\\
Claim-type tagging & 4 & 72.1 & 96.3\\
\bottomrule
\end{tabular}
\end{table}

\subsection{Label verification}\label{sec:labels}
Each claim carries its generation target (\texttt{label\_orig}). GPT-4o-mini \cite{openai2024gpt4o} re-labels every pair without seeing the target (\texttt{label\_gpt}), using the guideline prompt in Appendix~\ref{app:prompts}. The two labels agree on 9,015 of the 10,034 released pairs (89.8\%), all of which were kept. The other 1,019 pairs (10.2\%) are conflicts that a human reviewer resolved. Conflicts that the reviewer could not resolve were discarded; their number was not logged. Conflicts were adjudicated by a human reviewer choosing among all three labels, and pairs without a clear resolution were discarded.

\begin{figure}[t]
\centering
\includegraphics[width=0.78\textwidth]{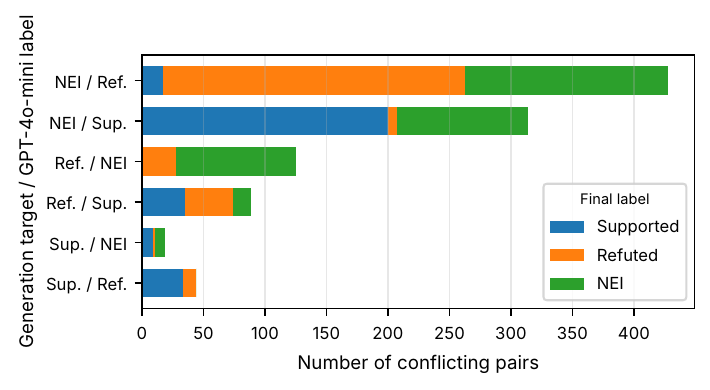}
\caption{Label verification. Each bar is one kind of conflict (generation target / GPT-4o-mini label) among the 1,019 adjudicated pairs, split by the final label chosen by the human adjudicator. Most conflicts involve \lNEI, and the target label is often overturned.}
\label{fig:flow}
\end{figure}

Verification changed labels substantially (Fig.~\ref{fig:flow} and Table~\ref{tab:conflicts}). Of the pairs generated as \lNEI, 470 ended up \lSup\ or \lRef, and 112 pairs generated as \lRef\ ended up \lNEI, typically because the generator ``substituted'' a figure that the evidence never stated. The final label balance is therefore a result of verification, not of generation alone. Adjudicators sided with GPT-4o-mini in 59\% of conflicts, with the generation target in 37\%, and chose a third label in 4\%.

\begin{table}[t]
\caption{Adjudicated conflicts between the generation target and GPT-4o-mini's blind label, and the final human label, in the released data.}
\label{tab:conflicts}
\centering
\begin{tabular}{llrrr}
\toprule
 & & \multicolumn{3}{c}{\textbf{Final label}}\\
\cmidrule(lr){3-5}
\textbf{Generation target} & \textbf{GPT-4o-mini} & \textsc{Sup.} & \textsc{Ref.} & \lNEI\\
\midrule
\lNEI & \lRef & 17 & 246 & 165\\
\lNEI & \lSup & 200 & 7 & 107\\
\lRef & \lNEI & 1 & 27 & 97\\
\lRef & \lSup & 35 & 39 & 15\\
\lSup & \lNEI & 9 & 2 & 8\\
\lSup & \lRef & 33 & 11 & 0\\
\midrule
\multicolumn{2}{l}{Total (1,019 conflicts)} & 295 & 332 & 392\\
\bottomrule
\end{tabular}
\end{table}

\subsection{Human re-annotation}\label{sec:human}
The verification process measures pipeline consistency, not independent annotation reliability, because the adjudicated label depends on the other two.\footnote{Fleiss' $\kappa$ across the three label sources on the 1,003-pair development set is 0.896. We report it only as a consistency statistic.} Pairs on which both LLMs agreed (about 90\%) were never inspected by a human, and both LLMs can be wrong together. A manual audit found such cases: a claim adding ``about 85\%'' to evidence that gives no figure, and a claim contradicting a member list that the evidence does not present as complete, were labeled \lRef\ instead of \lNEI.

\begin{figure}[t]
\centering
\includegraphics[width=0.48\textwidth]{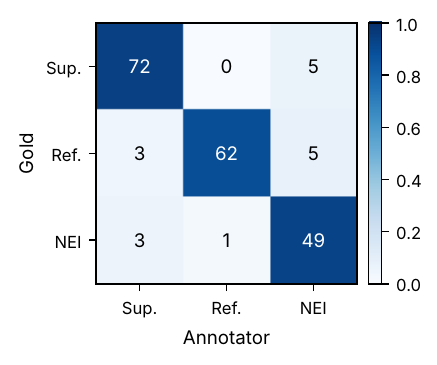}
\caption{Blind re-annotation of 200 random test pairs by annotator 1 against the gold labels (rows: gold label; shading: row-normalized). Most disagreements are gold \lSup\ or \lRef\ pairs judged \lNEI.}
\label{fig:confhuman}
\end{figure}

To estimate label quality directly, the first author (annotator~1), who did not take part in adjudication, re-labeled 200 randomly sampled test pairs with an annotation tool that hid all labels and randomized the order, following the guidelines in Appendix~\ref{app:guidelines}. Agreement with gold is 91.5\% (Cohen's $\kappa = 0.871$). Of the 17 disagreements (Fig.~\ref{fig:confhuman}), 10 are gold \lSup\ or \lRef\ pairs that the annotator judged \lNEI, the same boundary as in the audit above. On adjudication with access to both labels, 9 disagreements were gold-label errors, 5 were annotator errors, and 3 were genuinely ambiguous, implying a label error rate of about 4.5\% (9/200). This is a lower bound, because errors on which the annotator and the gold label agree cannot be detected. Most gold errors are claims that add a detail absent from the evidence (an actor, a date, or a qualifier such as ``record high'') yet are labeled \lSup\ or \lRef. The release adds the corrected labels for these 9 pairs as a separate field; all results in this paper use the original gold labels, and correcting them would change any test accuracy by at most 0.9 points (9 of 1,004 items). Re-labeling 50 of the pairs one week later gives the same label for 90\% of them (intra-annotator $\kappa = 0.849$).

To measure agreement between independent people, a second annotator, a native Vietnamese speaker with a background in finance and economics who is not an author and took no part in dataset construction or adjudication, labeled the same 200 pairs with the same guidelines and tool, in a different random order and without access to any existing label. The two annotators agree on 89.0\% of the pairs (inter-annotator Cohen's $\kappa = 0.835$), and the second annotator agrees with gold on 89.5\% ($\kappa = 0.842$); Fleiss' $\kappa$ across the two annotators and the gold labels is 0.849 (Table~\ref{tab:annot}). Disagreements again concentrate on the \lSup/\lNEI\ boundary: 11 of the 22 inter-annotator disagreements are pairs that the first annotator labeled \lSup\ and the second \lNEI, and 13 of the second annotator's 21 disagreements with gold are gold \lSup\ pairs judged \lNEI. Where the two annotators agree with each other (178 pairs), gold matches them on 95.5\%; on the remaining 8 pairs both annotators chose the same label against gold, consistent with the label error rate estimated above. Because annotator~1 is an author, we regard annotator~2's figures as the more independent estimate.

\begin{table}[t]
\caption{Agreement on 200 random test pairs labeled blind by two annotators.}
\label{tab:annot}
\centering
\begin{tabular}{lcc}
\toprule
\textbf{Pair} & \textbf{Agreement (\%)} & \textbf{Cohen's $\kappa$}\\
\midrule
Annotator 1 vs.\ annotator 2 & 89.0 & 0.835\\
Annotator 1 vs.\ gold & 91.5 & 0.871\\
Annotator 2 vs.\ gold & 89.5 & 0.842\\
Annotator 1, first vs.\ second pass (50 pairs) & 90.0 & 0.849\\
\midrule
Fleiss' $\kappa$ (annotator 1, annotator 2, gold) & \multicolumn{2}{c}{0.849}\\
\bottomrule
\end{tabular}
\end{table}

\subsection{Statistics}\label{sec:stats}
\begin{figure}[t]
\centering
\includegraphics[width=\textwidth]{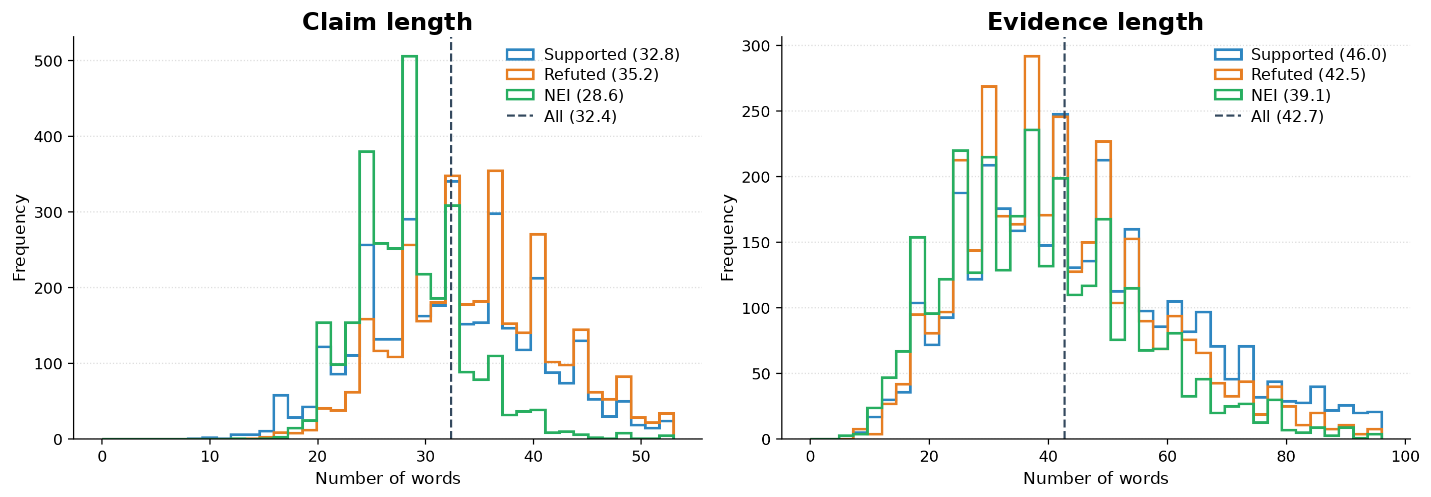}
\caption{Length distribution of claims and evidence by label (number of words; legend values are means). The plotted range omits the longest items (maximum 86 words for claims and 151 for evidence).}
\label{fig:lengths}
\end{figure}

\begin{figure}[t]
\centering
\includegraphics[width=0.7\textwidth]{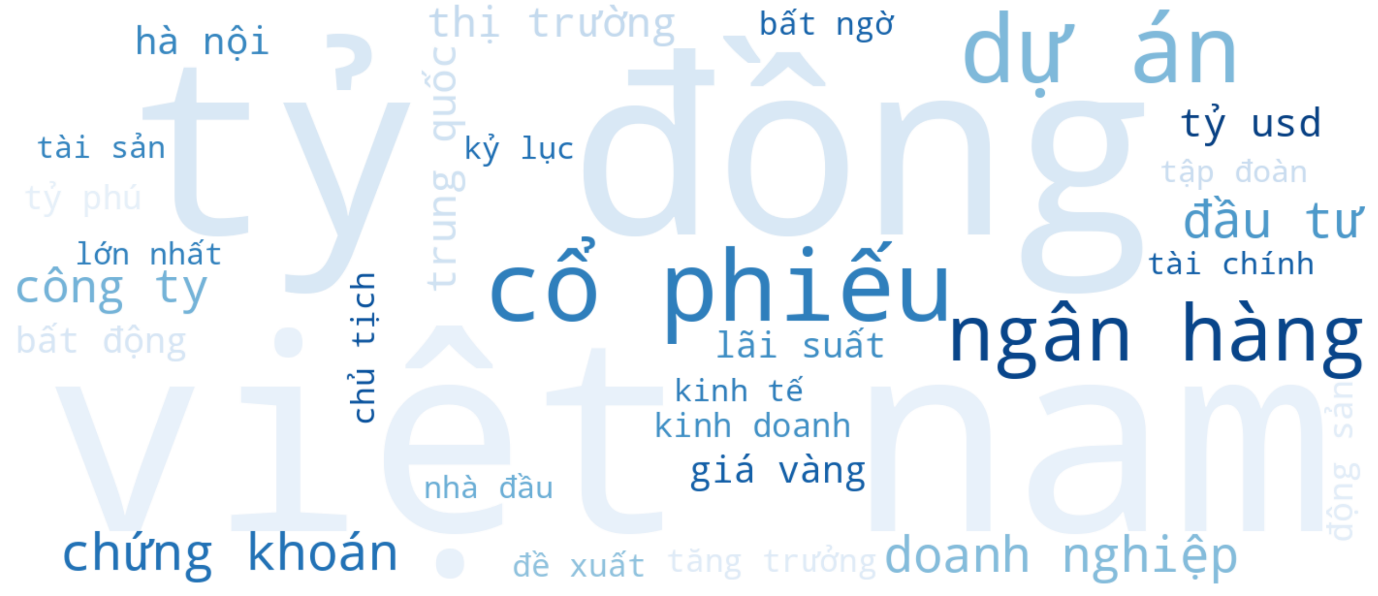}
\caption{Most frequent words and phrases in ViFinFactCheck (Vietnamese). Monetary units (\textit{tỷ đồng} ``billion VND'', \textit{tỷ USD} ``billion USD''), market terms (\textit{cổ phiếu} ``stock'', \textit{lãi suất} ``interest rate'', \textit{giá vàng} ``gold price''), and institutions (\textit{ngân hàng} ``bank'', \textit{doanh nghiệp} ``enterprise'') dominate.}
\label{fig:wordcloud}
\end{figure}

The main split contains 10,034 pairs, split 80/10/10 with label stratification (Table~\ref{tab:stats}). Each source article contributes a single pair (of the 9,955 distinct evidence passages, 9,918 occur with exactly one claim), so no article appears in more than one split; only 1.2\% of test evidence passages also occur in training. Labels are near-balanced (35.6/34.6/29.8\% for \lSup/\lRef/\lNEI); \lNEI\ is slightly less frequent because \lNEI\ claims were the hardest to generate and the most often discarded or relabeled during verification. The 17 fine-grained topics group into eight categories, each covering 6--16\% of the data (Table~\ref{tab:topics}), so no single area dominates. Comparison and temporal claims are the most frequent claim types; statistical claims, which require exact figure matching, and causal claims, which require reasoning about cause and effect, each make up about 15\% (Table~\ref{tab:types}; results by claim type are in Appendix~\ref{app:claimtype}). Claims are 32.4 words long on average and evidence passages 42.7 words; \lNEI\ claims are the shortest (Fig.~\ref{fig:lengths}). Evidence has a larger vocabulary than claims (24,055 vs.\ 15,731 word types), reflecting more varied terminology in source reporting. Monetary units, market terms, and institution names dominate the vocabulary (Fig.~\ref{fig:wordcloud}).

\begin{table}[t]
\caption{Dataset statistics (lengths in words).}
\label{tab:stats}
\centering
\begin{tabular}{lrrrr}
\toprule
 & \textbf{Train} & \textbf{Dev} & \textbf{Test} & \textbf{Total}\\
\midrule
\# pairs & 8,027 & 1,003 & 1,004 & 10,034\\
\lSup & 2,858 & 357 & 358 & 3,573\\
\lRef & 2,774 & 346 & 347 & 3,467\\
\lNEI & 2,395 & 300 & 299 & 2,994\\
Avg.\ claim length & 32.4 & 32.2 & 32.4 & 32.4\\
Avg.\ evidence length & 42.6 & 42.8 & 43.7 & 42.7\\
Max.\ claim length & 86 & 71 & 64 & 86\\
Max.\ evidence length & 151 & 122 & 118 & 151\\
\bottomrule
\end{tabular}
\end{table}

\begin{table}[t]
\caption{Topic categories per split. The 17 fine-grained topics are grouped into seven categories and ``Other''.}
\label{tab:topics}
\centering
\begin{tabular}{lrrrrr}
\toprule
\textbf{Topic category} & \textbf{Train} & \textbf{Dev} & \textbf{Test} & \textbf{Total} & \textbf{\%}\\
\midrule
Enterprise & 1,284 & 158 & 149 & 1,591 & 15.9\\
Macroeconomics & 1,235 & 165 & 168 & 1,568 & 15.6\\
Banking & 1,165 & 122 & 160 & 1,447 & 14.4\\
Digital economy & 1,084 & 134 & 137 & 1,355 & 13.5\\
International finance & 1,071 & 130 & 138 & 1,339 & 13.3\\
Real estate & 1,045 & 144 & 129 & 1,318 & 13.1\\
Economy (general) & 616 & 102 & 72 & 790 & 7.9\\
Other & 527 & 48 & 51 & 626 & 6.2\\
\midrule
Total & 8,027 & 1,003 & 1,004 & 10,034 & 100\\
\bottomrule
\end{tabular}
\end{table}

\begin{table}[t]
\caption{Rule-based claim types.}
\label{tab:types}
\centering
\begin{tabular}{lrr}
\toprule
\textbf{Claim type} & \textbf{Pairs} & \textbf{\%}\\
\midrule
Comparison & 3,583 & 35.7\\
Temporal & 2,632 & 26.2\\
Statistical & 1,499 & 14.9\\
Causal & 1,469 & 14.6\\
Other & 851 & 8.5\\
\midrule
Total & 10,034 & 100\\
\bottomrule
\end{tabular}
\end{table}

\subsection{Artifact diagnostics}\label{sec:artifacts}
\begin{figure}[t]
\centering
\includegraphics[width=0.72\textwidth]{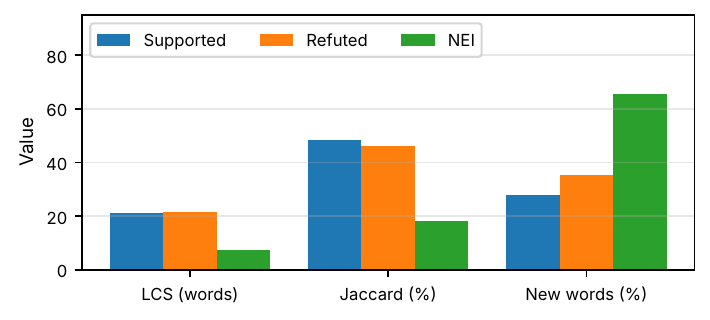}
\caption{Claim--evidence lexical overlap by label: longest common subsequence (words), Jaccard overlap, and share of claim words absent from the evidence.}
\label{fig:overlap}
\end{figure}

Lexical overlap reflects the construction (Fig.~\ref{fig:overlap}). After VnCoreNLP word segmentation, \lNEI\ claims share far fewer words with their evidence (Jaccard 18.2\%, new-word rate 65.6\%) than \lSup\ and \lRef\ claims (Jaccard 48.3\% and 46.3\%), and they are shorter (28.6 words on average, vs.\ 32.8 for \lSup\ and 35.2 for \lRef). Overlap alone could therefore reveal \lNEI. Part-of-speech tags of the new words (PhoNLP) show that nouns are the largest group for all labels, particularly for \lNEI, whose claims typically add an institution, indicator, or event absent from the evidence; \lRef\ claims contain relatively more numerals, reflecting numeric substitution, and \lSup\ claims relatively more verbs, reflecting paraphrase. \lNEI\ claims also contain fewer numbers (3.0 per claim on average, against about 4.3 for \lSup\ and \lRef), although the mere presence of a number is close to label-neutral (PMI $\approx 0$ for all labels).

Table~\ref{tab:pmi} lists the claim tokens with the highest pointwise mutual information (PMI) with each label. The maximum value is about 1.10. \lNEI\ is associated with evaluative and causal words, consistent with the information-preserving extension strategy. \lSup\ and \lRef\ show no comparably distinctive tokens. Because the maximum attainable PMI depends on the label prior, these values show which tokens are associated with each label but not how strong the artifacts are. To measure how much of the task is solvable without reading the evidence, we train a claim-only model and derive a hard subset from its errors (Sections~\ref{sec:setup} and \ref{sec:hard}). Test articles are disjoint from training articles, so such cues cannot come from memorized facts.

\begin{table}[t]
\caption{Claim tokens with the highest PMI per label. Tokens are Vietnamese syllables; English glosses are given in quotes and are approximate for syllables that usually occur inside compound words.}
\label{tab:pmi}
\centering
\begin{tabular}{lp{0.8\textwidth}}
\toprule
\textbf{Label} & \textbf{Tokens (PMI)}\\
\midrule
\lSup & \textit{hoặc} ``or'' (0.85), \textit{phụ} ``secondary'' (0.77), \textit{chưa} ``not yet'' (0.69), \textit{gần} ``nearly'' (0.63), \textit{gồm} ``include'' (0.59)\\
\lRef & \textit{biểu} ``express; table'' (0.97), \textit{vừa} ``just'' (0.91), \textit{dấu} ``mark, sign'' (0.86), \textit{biết} ``know'' (0.82), \textit{thay} ``replace'' (0.72)\\
\lNEI & \textit{nhờ} ``thanks to'' (1.10), \textit{ít} ``little'' (1.09), \textit{hút} ``attract'' (1.07), \textit{xấu} ``bad'' (1.03), \textit{hại} ``harm'' (0.99)\\
\bottomrule
\end{tabular}
\end{table}

%% =====================================================================
\section{Experimental Setup}\label{sec:setup}

\subsection{Fine-tuned encoders}
We fine-tune nine encoders as three-way sequence classifiers on the input \texttt{[CLS] claim [SEP] evidence [SEP]}: mBERT \cite{devlin-etal-2019-bert}, XLM-R base and large \cite{conneau-etal-2020-unsupervised}, PhoBERT base-v2 and large \cite{nguyen-tuan-nguyen-2020-phobert}, CafeBERT \cite{do-etal-2024-vlue}, two multilingual Sentence-BERT encoders (MiniLM-L12 and MPNet-base) \cite{reimers-gurevych-2019-sentence}, and DeBERTa-v3-base \cite{he2023debertav3}. All models share one protocol: AdamW (learning rate $2\times10^{-5}$, weight decay 0.01), effective batch size 16, 5 epochs with 10\% linear warm-up, gradient clipping at 1.0, maximum sequence length 256, and the checkpoint with the best dev macro-F1. Inputs are not word-segmented for any model. Because PhoBERT was pre-trained on word-segmented text, we also train both PhoBERT models on input segmented with VnCoreNLP (RDRSegmenter) \cite{vu-etal-2018-vncorenlp} and report them separately. DeBERTa-v3-base is the English checkpoint. Every model is trained with three seeds, and we report mean\,$\pm$\,standard deviation.

\subsection{Prompted LLMs}
We prompt DeepSeek-V3 (a mixture-of-experts model with 671B parameters, 37B active per token) and GPT-4o-mini, which took part in construction, and three construction-independent open-weight models: Qwen2.5-72B-Instruct \cite{qwen2025qwen25}, Gemma-3-27B-it \cite{gemmateam2025gemma3}, and Llama-3.3-70B-Instruct \cite{grattafiori2024llama3}. Models receive the claim and the gold evidence and return one label at temperature 0 under two prompts (Appendix~\ref{app:prompts}): a \emph{guideline prompt} with label definitions, decision rules, and three hand-written illustrations, and a \emph{3-shot prompt} with brief definitions and three demonstrations from the training split (the first example of each label). To separate the effect of the demonstrations from that of the decision rules, we also run the three construction-independent LLMs with the guideline prompt followed by the same three training demonstrations (\emph{guideline + demonstrations}). Finally, we test whether explicit reasoning helps with a reasoning model, Qwen3.7-Plus with thinking enabled (medium effort), under the guideline prompt; it took no part in construction and was queried on 1 December 2026. The guideline prompt is the one used for blind re-labeling during construction (Section~\ref{sec:labels}). All LLMs were queried through OpenRouter on 26 September 2026 (gold evidence) and 3--4 October 2026 (open corpus) (model identifiers in Table~\ref{tab:settings}). The OpenRouter identifier \texttt{deepseek/deepseek-chat} serves the DeepSeek-V3 release of 26 December 2024; claims were generated through the same identifier, so the generator evaluated in Section~\ref{sec:pipeline} is the model that wrote the claims.

\subsection{Open-corpus pipeline}\label{sec:pipeline-setup}
\begin{figure}[t]
\centering
\includegraphics[width=0.66\textwidth]{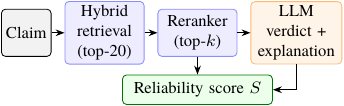}
\caption{Open-corpus baseline. The components are standard; the pipeline serves as an end-to-end reference, not as a methodological contribution.}
\label{fig:pipeline}
\end{figure}

In deployment, a user supplies only a claim. We therefore evaluate a standard retrieval-augmented pipeline (Fig.~\ref{fig:pipeline}) over all 16,686 articles, split into 147,232 chunks of 150 words with a 50-word overlap. The sparse index is BM25 \cite{robertson2009bm25} (rank-bm25 implementation). The dense index encodes every chunk with multilingual-e5-base \cite{wang2022e5} into 768-dimensional vectors, using the \texttt{query:} and \texttt{passage:} prefixes required by the model; vectors are L2-normalized and searched with an exact inner-product FAISS index (\texttt{IndexFlatIP}) \cite{johnson2021faiss}, so that scores are cosine similarities. For a claim $q$ and chunk $d$, the hybrid score is
\begin{equation}
S_{\text{hybrid}}(q,d) = w_{\text{BM25}}\,\hat{S}_{\text{BM25}}(q,d) + w_{\text{dense}}\,S_{\text{dense}}(q,d),
\end{equation}
where $\hat{S}_{\text{BM25}}$ is the BM25 score min--max normalized to $[0,1]$ and $(w_{\text{BM25}}, w_{\text{dense}}) = (0.4, 0.6)$ was chosen by grid search on dev for Recall@3 \cite{luan-etal-2021-sparse}. The top-20 chunks are reranked by the cross-encoder \texttt{mmarco-mMiniLMv2-L12-H384-v1} \cite{bonifacio2021mmarco}, a multilingual model trained on mMARCO, a machine-translated MS MARCO that includes Vietnamese; it reads the claim and the chunk jointly, and the top-$k$ are passed to the LLM. We select $k \in \{1,3,5,7\}$ on dev with DeepSeek-V3, which gives $k=7$, and also report $k=3$, the setting of our original prototype. The LLM uses the guideline prompt extended to return JSON with a label, a short explanation, and a verbalized confidence (temperature 0). To isolate the cost of retrieval, we also run the same prompt with the gold passage. The components are standard; their role is to measure how much accuracy is lost when evidence has to be found, and where that loss comes from.

\subsection{Evaluation}
We report accuracy and macro-F1. To compare models on the same items, we take each encoder's majority vote over seeds and use one-sided paired bootstrap resampling with 1,000 samples \cite{berg-kirkpatrick-etal-2012-empirical,dror-etal-2018-hitchhikers}. To measure how much of the task is solvable without evidence, we train DeBERTa-v3 on claims alone and define the \emph{hard subset} as the 219 test items that this claim-only model misclassifies in at least two of three seeds (105 \lRef, 83 \lSup, 31 \lNEI), following Gururangan et al.~\cite{gururangan-etal-2018-annotation}. For encoders, hard-subset accuracy is the mean over the three seeds. With 219 items, a binomial 95\% interval around an accuracy of 80\% spans about $\pm$5.3 points, so hard-subset differences of a few points between models are not reliable. To check that the subset does not depend on the English claim-only model, we also train XLM-R-large and PhoBERT-base-v2 on claims alone (Section~\ref{sec:hard}). For retrieval, a hit is a retrieved chunk that contains the claim's source passage; such a chunk exists for every test claim. Table~\ref{tab:settings} summarizes the settings. Encoders were trained with PyTorch and Hugging Face Transformers on Google Colaboratory GPUs.

\begin{table}[t]
\caption{Summary of experimental settings.}
\label{tab:settings}
\centering
\small
\begin{tabular}{>{\raggedright\arraybackslash}p{0.3\textwidth}>{\raggedright\arraybackslash}p{0.6\textwidth}}
\toprule
\textbf{Component} & \textbf{Setting}\\
\midrule
\multicolumn{2}{l}{\textit{Fine-tuned encoders}}\\
Input & \texttt{[CLS] claim [SEP] evidence [SEP]}, max.\ 256 tokens; no word segmentation (PhoBERT also with VnCoreNLP segmentation)\\
Optimization & AdamW, lr $2\times10^{-5}$, weight decay 0.01, effective batch 16, 5 epochs, 10\% linear warm-up, gradient clipping 1.0\\
Model selection & Best dev macro-F1; 3 seeds, mean $\pm$ std\\
Claim-only baselines & DeBERTa-v3-base (defines the hard subset), XLM-R-large, PhoBERT-base-v2; claim alone, same protocol\\
\midrule
\multicolumn{2}{l}{\textit{Prompted LLMs}}\\
Models & DeepSeek-V3, GPT-4o-mini, Qwen2.5-72B, Gemma-3-27B, Llama-3.3-70B (OpenRouter)\\
API identifiers & \texttt{deepseek/deepseek-chat}, \texttt{openai/gpt-4o-mini}, \texttt{qwen/qwen-2.5-72b-instruct}, \texttt{google/gemma-3-27b-it}, \texttt{meta-llama/llama-3.3-70b-instruct}, \texttt{qwen/qwen3.7-plus} (reasoning)\\
Decoding & Temperature 0, single run\\
Prompts & Guideline prompt; 3-shot prompt (Appendix~\ref{app:prompts})\\
\midrule
\multicolumn{2}{l}{\textit{Open-corpus pipeline}}\\
Corpus & 16,686 articles, 147,232 chunks of 150 words, 50-word overlap\\
Sparse / dense retrieval & BM25; multilingual-e5-base, 768-d, FAISS \texttt{IndexFlatIP}\\
Fusion & $0.4\,\hat{S}_{\text{BM25}} + 0.6\,S_{\text{dense}}$, top-20\\
Reranker & \texttt{mmarco-mMiniLMv2-L12-H384-v1}, top-$k$, $k\in\{1,3,5,7\}$\\
Verdict & Guideline prompt with JSON output (label, explanation, confidence)\\
Reliability score & Grid over $(\alpha,\beta,\gamma)$, step 0.1, each $\geq 0.1$, sum 1 (36 combinations), selected by dev AUROC\\
\bottomrule
\end{tabular}
\end{table}

%% =====================================================================
\section{Results with Gold Evidence}\label{sec:results}

\begin{table}[p]
\caption{Test results (\%). \emph{Hard}: accuracy on the 219 items the claim-only model gets wrong (mean over seeds for encoders). $^\ast$Claim generator. $^\dagger$Label verifier during construction (Section~\ref{sec:labels}); not an independent estimate. $^\ddagger$Agreement of two annotators' blind labels with gold on 200 random test items.}
\label{tab:main}
\centering
\begin{tabular}{lccc}
\toprule
\textbf{Model} & \textbf{Accuracy} & \textbf{Macro-F1} & \textbf{Hard}\\
\midrule
\multicolumn{4}{l}{\textit{Fine-tuned, gold evidence (mean $\pm$ std over 3 seeds)}}\\
CafeBERT & 93.63{\scriptsize$\pm$0.30} & 93.55{\scriptsize$\pm$0.30} & 79.15\\
mBERT & 93.59{\scriptsize$\pm$0.40} & 93.52{\scriptsize$\pm$0.41} & 80.82\\
XLM-R-large & 93.53{\scriptsize$\pm$0.17} & 93.45{\scriptsize$\pm$0.20} & 80.52\\
PhoBERT-large & 93.36{\scriptsize$\pm$0.60} & 93.35{\scriptsize$\pm$0.60} & 80.82\\
DeBERTa-v3-base & 93.36{\scriptsize$\pm$1.00} & 93.28{\scriptsize$\pm$0.99} & 80.21\\
PhoBERT-base-v2 & 92.70{\scriptsize$\pm$0.25} & 92.71{\scriptsize$\pm$0.26} & 81.28\\
XLM-R-base & 92.70{\scriptsize$\pm$0.60} & 92.65{\scriptsize$\pm$0.59} & 76.71\\
SBERT-MPNet & 90.41{\scriptsize$\pm$0.57} & 90.35{\scriptsize$\pm$0.56} & 72.60\\
SBERT-MiniLM & 89.34{\scriptsize$\pm$0.75} & 89.39{\scriptsize$\pm$0.75} & 66.97\\
PhoBERT-large, word-segmented & 92.90{\scriptsize$\pm$0.30} & 92.83{\scriptsize$\pm$0.30} & 78.69\\
PhoBERT-base-v2, word-segmented & 93.63{\scriptsize$\pm$0.20} & 93.57{\scriptsize$\pm$0.21} & 81.28\\
\midrule
\multicolumn{4}{l}{\textit{LLM, guideline prompt, gold evidence}}\\
GPT-4o-mini$^\dagger$ & 95.22 & 95.08 & 91.32\\
Qwen2.5-72B & 94.12 & 94.01 & 84.47\\
Gemma-3-27B & 93.33 & 93.14 & 85.39\\
DeepSeek-V3$^\ast$ & 93.13 & 92.99 & 83.11\\
Llama-3.3-70B & 92.93 & 92.77 & 87.21\\
\midrule
\multicolumn{4}{l}{\textit{LLM, 3-shot prompt, gold evidence}}\\
Llama-3.3-70B & 92.83 & 92.49 & 88.13\\
GPT-4o-mini$^\dagger$ & 91.83 & 91.49 & 90.87\\
Gemma-3-27B & 91.83 & 91.67 & 83.11\\
DeepSeek-V3$^\ast$ & 91.63 & 91.53 & 79.00\\
Qwen2.5-72B & 91.04 & 90.98 & 79.91\\
\midrule
\multicolumn{4}{l}{\textit{LLM, guideline prompt + 3 training demonstrations, gold evidence}}\\
Gemma-3-27B & 92.73 & 92.43 & 88.13\\
Qwen2.5-72B & 92.43 & 92.22 & 82.19\\
Llama-3.3-70B & 89.14 & 88.37 & 84.47\\
\midrule
\multicolumn{4}{l}{\textit{Reasoning LLM, guideline prompt, gold evidence}}\\
Qwen3.7-Plus (thinking) & 92.63 & 92.62 & 83.56\\
\midrule
\multicolumn{4}{l}{\textit{Guideline prompt with JSON output, gold passage (reference for the open corpus)}}\\
DeepSeek-V3$^\ast$ & 92.93 & 92.69 & 86.30\\
GPT-4o-mini$^\dagger$ & 94.82 & 94.68 & 90.87\\
\midrule
\multicolumn{4}{l}{\textit{Open corpus (RAG), guideline prompt with JSON output}}\\
DeepSeek-V3$^\ast$, $k{=}7$ & 85.86 & 85.34 & 79.00\\
GPT-4o-mini$^\dagger$, $k{=}7$ & 81.57 & 80.21 & 79.00\\
DeepSeek-V3$^\ast$, $k{=}3$ & 84.86 & 84.46 & 79.45\\
GPT-4o-mini$^\dagger$, $k{=}3$ & 83.47 & 82.59 & 81.74\\
\midrule
\multicolumn{4}{l}{\textit{Reference points}}\\
Claim-only DeBERTa-v3 & 77.19{\scriptsize$\pm$0.46} & 77.22{\scriptsize$\pm$0.52} & --\\
Claim-only XLM-R-large & 77.46{\scriptsize$\pm$0.55} & 77.51{\scriptsize$\pm$0.56} & --\\
Claim-only PhoBERT-base-v2, word-segmented & 73.84{\scriptsize$\pm$0.50} & 73.81{\scriptsize$\pm$0.63} & --\\
Majority class & 35.66 & 17.52 & --\\
Human annotator 1$^\ddagger$ & 91.50 & 91.21 & --\\
Human annotator 2$^\ddagger$ & 89.50 & 89.10 & --\\
\bottomrule
\end{tabular}
\end{table}

\subsection{Overall performance (RQ1)}
With gold evidence, the synthetic split is close to saturated (Table~\ref{tab:main}). The seven strongest encoders lie between 92.70\% and 93.63\% and are not significantly different from the best one (CafeBERT; $p \geq 0.07$); only the two Sentence-BERT encoders, which were pre-trained for sentence similarity rather than cross-attention classification, are significantly worse ($p < 0.001$). Without word segmentation, multilingual and Vietnamese-specific encoders perform on par, and the English DeBERTa-v3 checkpoint is competitive, which suggests that the figures, dates, and named entities that drive most labels are handled adequately by subword vocabularies of either kind. PhoBERT was pre-trained on segmented text, and VnCoreNLP segmentation raises PhoBERT-base-v2 from 92.70\% to 93.63\%, level with the best encoder, but not PhoBERT-large (93.36\% unsegmented, 92.90\% segmented; Table~\ref{tab:main}). Segmentation therefore does not change the conclusion that the two kinds of encoder perform on par. A single-run ranking would be misleading: DeBERTa-v3 alone varies from 92.33\% to 94.32\% across seeds, a range wider than the gap between the first and seventh encoder.

The three construction-independent LLMs reach 92.9--94.1\% without any training. These scores exceed the agreement of the two annotators with the gold labels (89.5\% and 91.5\%; Section~\ref{sec:human}), but this does not show that LLMs verify better than people. About 90\% of the gold labels are pairs on which the generation target and GPT-4o-mini agreed without human inspection, so the gold labels may share the preferences of LLMs. We therefore also score every model against the human label on the 178 test pairs where both annotators agree: gold agrees with this human label on 95.5\% of them, and every model's accuracy changes by at most 2.8 points (5 items). GPT-4o-mini, which produced the second construction label, loses the most (96.6\,$\rightarrow$\,93.8), whereas the three construction-independent LLMs stay at 95.5--96.6\% and the strongest encoders (majority vote over seeds) at 93.8--95.5\%. The strong LLM scores are therefore not an artifact of LLM-made gold labels, although the gold labels may slightly favor GPT-4o-mini. With gold evidence, \lRef\ has the lowest F1 for most encoders (0.87--0.93) and \lNEI\ for every LLM under the guideline prompt (0.90--0.93). For every LLM, the 3-shot prompt is worse than the guideline prompt (by 0.1--3.4 points). The demonstrations themselves account for much of this gap: adding the same three training demonstrations to the guideline prompt, with its rules unchanged, lowers accuracy for all three construction-independent LLMs (Qwen2.5-72B 94.1\,$\rightarrow$\,92.4, Gemma-3-27B 93.3\,$\rightarrow$\,92.7, Llama-3.3-70B 92.9\,$\rightarrow$\,89.1). Llama-3.3-70B then recognizes only 69\% of \lNEI\ claims and labels most of the rest \lRef. Explicit reasoning does not help either: Qwen3.7-Plus with thinking enabled reaches 92.6\%, within the range of the non-reasoning LLMs. It over-predicts \lNEI\ (precision 0.86 for \lNEI, recall 0.87 for \lSup), which suggests that longer deliberation makes the model stricter about what the evidence states rather than better at comparing figures.

\subsection{Pipeline models (RQ3)}\label{sec:pipeline}
Two LLMs took part in construction, and they are affected differently. \emph{Generator:} DeepSeek-V3 wrote the claims, and we evaluate the same model release through the same identifier (Section~\ref{sec:setup}). It could favor its own outputs \cite{panickssery2024llm}, but it ranks fourth of five with the guideline prompt (93.13\%), inside the range of the three independent models, and its verdicts match its own generation targets on only 90.9\% of test items. We find no evidence of a generator advantage. \emph{Verifier:} GPT-4o-mini re-labeled every pair with the same guideline prompt, and adjudicators sided with it in 59\% of conflicts (Section~\ref{sec:labels}). Re-queried, it reproduces its construction-time labels on 98.6\% of test items, and its construction-time labels match the gold labels on 95.5\% of them, essentially its test accuracy (95.22\%). Its score thus measures agreement with its own annotations, not verification ability. We keep both models in Table~\ref{tab:main} for completeness but base our conclusions on the independent models. This illustrates a general risk for LLM-built benchmarks: models used for labeling should not be ranked on the result.

\subsection{Artifacts and the hard subset (RQ2)}\label{sec:hard}
Trained on claims alone, DeBERTa-v3 reaches 77.2\% accuracy against a majority baseline of 35.7\%, a stronger hypothesis-only effect than reported for SNLI \cite{gururangan-etal-2018-annotation,poliak-etal-2018-hypothesis}. All three labels are predictable from the claim (recall 0.86 for \lNEI, 0.77 for \lSup, and 0.70 for \lRef). The effect is not specific to an English model: claim-only XLM-R-large and word-segmented PhoBERT-base-v2 reach 77.5\% and 73.8\%, and 68.0\% of the hard subset (149 of 219 items) is also misclassified by both of them. This is not leakage: no test article appears in training, only 1.2\% of test evidence passages appear in training, and claim-only accuracy is not higher on those items. The cue is therefore the style of label-controlled generation. Evidence still matters, adding 16 points for the same architecture.

\begin{figure}[t]
\centering
\includegraphics[width=0.78\textwidth]{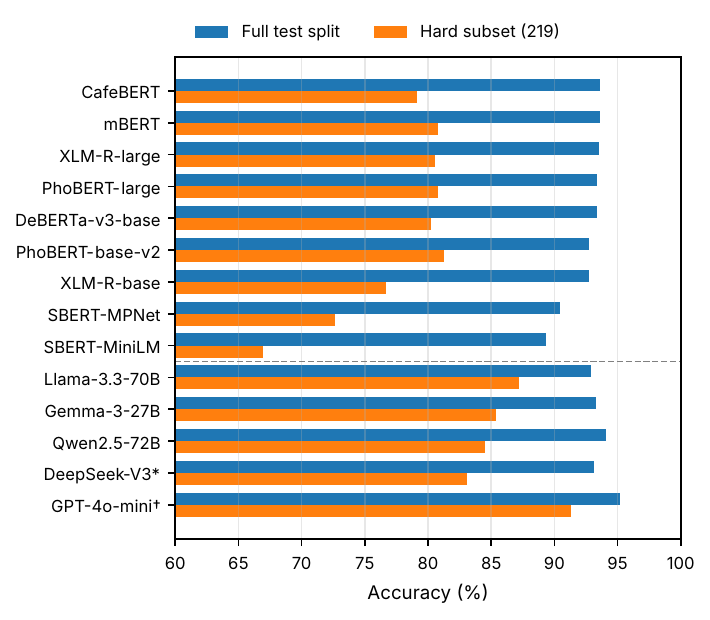}
\caption{Accuracy on the full test split and on the hard subset (the 219 items a claim-only model gets wrong). Fine-tuned encoders are above the dashed line and LLMs with the guideline prompt below. Fine-tuned encoders lose 11--22 points; the three construction-independent LLMs lose 6--10. $^\ast$Claim generator. $^\dagger$Label verifier.}
\label{fig:hard}
\end{figure}

On the hard subset (Fig.~\ref{fig:hard}), encoders fall from 95--98\% on the remaining items to 67--81\%, whereas the three construction-independent LLMs, which were never trained on the split, keep 84--87\%. Bootstrap 95\% intervals on this subset span about $\pm$5 points. The LLMs are therefore clearly ahead of the weaker encoders (XLM-R-base and the SBERT models, 67--77\%), but their lead of 3--6 points over the strongest encoders (79--81\%) is within the uncertainty of the subset. With the 3-shot prompt, hard-subset accuracy drops for Qwen2.5-72B (84.5\,$\rightarrow$\,79.9), Gemma-3-27B (85.4\,$\rightarrow$\,83.1), and DeepSeek-V3 (83.1\,$\rightarrow$\,79.0), and rises only for Llama-3.3-70B (87.2\,$\rightarrow$\,88.1). With the guideline prompt plus the same demonstrations, hard-subset accuracy falls for Qwen2.5-72B (84.5\,$\rightarrow$\,82.2) and Llama-3.3-70B (87.2\,$\rightarrow$\,84.5) but rises for Gemma-3-27B (85.4\,$\rightarrow$\,88.1). These changes are within the uncertainty of the subset, so we find no consistent evidence that training demonstrations pull LLMs toward the generation artifacts; their cost shows on the full split instead. The reasoning LLM reaches 83.6\% on the hard subset, also in the range of the other LLMs. Fine-tuning thus exploits generation artifacts, and the hard subset, not the full split, is the more informative measure of evidence-based verification. We release it with the data.

\subsection{Naturally occurring claims}\label{sec:real}
The hard subset still consists of generated claims. To test whether the results carry over to claims written by people, we built a small set of naturally occurring claims. The corpus contains about 6,600 articles that do not belong to any split (Section~\ref{sec:pipeline-setup}). From these articles we took complete sentences of 12--45 words that state a figure with a unit and are not first-person quotes or opinions, and used each sentence, as written by the journalist, as a claim. Each claim was paired with the most similar 150-word passage from a \emph{different} article, using the multilingual-e5-base index of the open-corpus pipeline. A pair was kept only if the cosine similarity was at least 0.85, the two texts shared at least one named entity, and they also shared a figure or had a similarity of at least 0.90. Pairs in which more than 80\% of the claim's words appear in the passage, typically syndicated copies of the same report, were removed. We kept at most one claim per article and sampled 350 pairs. Because the evidence comes from another article, many claims concern the same company or indicator as their passage but a different period or detail, so this set is dominated by \lNEI\ by construction.

The two annotators of Section~\ref{sec:human}, the first author and the external annotator with a finance background, labeled the 350 pairs independently with the guidelines in Appendix~\ref{app:guidelines}, plus a \emph{Skip} option for claims that are not verifiable statements. Excluding the three pairs either annotator skipped, they agree on 82.4\% of the pairs (Cohen's $\kappa = 0.59$, moderate agreement). Most disagreements (46 of 61) are between \lRef\ and \lNEI. We keep the 286 pairs on which both annotators agree (223 \lNEI, 40 \lRef, 23 \lSup). Because \lNEI\ dominates, accuracy is misleading on this set: predicting \lNEI\ for every pair gives 78.0\% accuracy but 29.2 macro-F1. We therefore compare models by macro-F1. We evaluate one checkpoint per encoder from the original runs and the five LLMs with the guideline prompt (Table~\ref{tab:real}).

\begin{table}[t]
\caption{Results on 286 naturally occurring claims (\%). \emph{Test F1}: macro-F1 on the generated test split (Table~\ref{tab:main}); brackets: 95\% bootstrap CI (5,000 resamples); $\Delta$: change in macro-F1. Encoders: one checkpoint each. LLMs: guideline prompt. $^\ast$Claim generator. $^\dagger$Label verifier.}
\label{tab:real}
\centering
\begin{tabular}{lcccc}
\toprule
\textbf{Model} & \textbf{Test F1} & \textbf{Accuracy} & \textbf{Macro-F1 [95\% CI]} & $\boldsymbol{\Delta}$\textbf{F1}\\
\midrule
CafeBERT & 93.55 & 56.99 & 53.69 [46.6, 60.1] & $-$39.9\\
XLM-R-large & 93.45 & 68.88 & 57.85 [51.0, 64.5] & $-$35.6\\
PhoBERT-large & 93.35 & 66.08 & 57.48 [50.3, 64.1] & $-$35.9\\
\midrule
Qwen2.5-72B & 94.01 & 74.48 & 66.95 [60.5, 72.9] & $-$27.1\\
Gemma-3-27B & 93.14 & 68.18 & 61.62 [55.3, 67.7] & $-$31.5\\
Llama-3.3-70B & 92.77 & 66.43 & 61.40 [54.8, 67.5] & $-$31.4\\
DeepSeek-V3$^\ast$ & 92.99 & 84.62 & 75.69 [68.5, 81.6] & $-$17.3\\
GPT-4o-mini$^\dagger$ & 95.08 & 76.92 & 69.18 [62.6, 75.3] & $-$25.9\\
\midrule
All \lNEI & -- & 77.97 & 29.21 & --\\
\bottomrule
\end{tabular}
\end{table}

Every model loses heavily. The three encoders fall from about 93.5 to 54--58 macro-F1, and their accuracy is below the all-\lNEI\ baseline. The three construction-independent LLMs fall to 61--67 and lose 27--32 points. Paired bootstrap tests (5,000 resamples) show that only Qwen2.5-72B is significantly better than the two strongest encoders ($+9.1$ over XLM-R-large, 95\% CI [$+2.3$, $+15.9$]); Gemma-3-27B and Llama-3.3-70B lead them by about 4 points, with intervals that include zero. The ranking also changes: DeepSeek-V3 is fourth of five LLMs on the generated split but first here (75.7), significantly ahead of every other model, including GPT-4o-mini ($+6.5$, CI [$+0.9$, $+11.9$]). No LLM took part in building this set, so this lead cannot come from self-preference, which is consistent with the absence of a generator advantage in Section~\ref{sec:pipeline}. The errors of the LLMs have one dominant direction. All five keep \lNEI\ precision of 0.95 or higher, but recognize only 58--86\% of \lNEI\ pairs, and their \lSup\ precision is 0.29--0.49 although \lSup\ recall is at least 0.87: they give a definite verdict to many pairs that both annotators judged unverifiable from the passage. This is the same failure as in the open-corpus setting (Section~\ref{sec:openNEI}). The set is small, with only 23 \lSup\ pairs, so per-class scores are noisy and the confidence intervals of macro-F1 span 12--14 points. Even their upper bounds (60--82), however, lie far below the 92.8--95.1 that the same models reach on the generated split. Scores on the generated split therefore measure verification of label-controlled claims, not of claims as journalists write them, and we release the 286 pairs as a challenge set.

%% =====================================================================
\section{Open-Corpus Verification (RQ4)}\label{sec:rag}

\subsection{Retrieval}
\begin{figure}[t]
\centering
\includegraphics[width=0.9\textwidth]{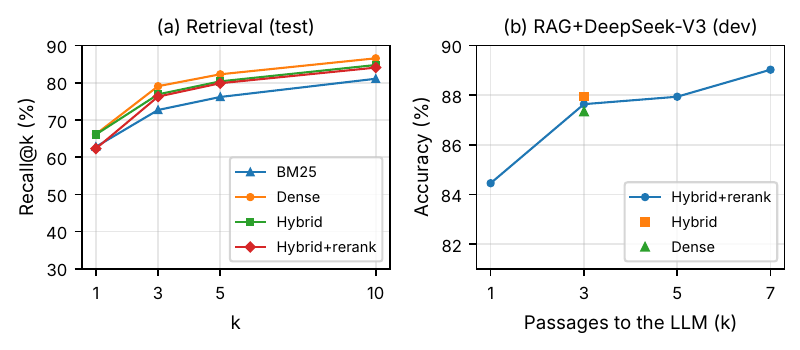}
\caption{(a) Recall@$k$ of the source passage on the test split: dense retrieval alone is best, and fusion and reranking do not help. (b) End-to-end dev accuracy of RAG+DeepSeek-V3 grows with the number of passages, while the choice of retriever at $k{=}3$ matters little.}
\label{fig:retrieval}
\end{figure}

Neither fusion nor reranking helps (Fig.~\ref{fig:retrieval}a and Table~\ref{tab:retrieval}). On the test split, dense retrieval alone is best (R@3 79.1\%, MRR 0.735), ahead of the hybrid (76.9\%, 0.726) and BM25 (72.7\%, 0.689). The reranker reorders the top-3 for 92\% of claims but lowers R@1 from 66.1\% to 62.3\% and MRR to 0.701; on dev, the hybrid is marginally best. The reranker covers Vietnamese, but it was trained on translated web-search queries, for which a passage on the right topic is relevant. Our claims require the passage that reports a specific figure for a specific period, and many corpus passages share the topic but report another period or figure; topical relevance judgments of this kind are therefore likely to promote near-misses.

\begin{table}[t]
\caption{Retrieval results (\%). A hit is a chunk containing the claim's source passage.}
\label{tab:retrieval}
\centering
\begin{tabular}{lccccc}
\toprule
\textbf{Retriever} & \textbf{R@1} & \textbf{R@3} & \textbf{R@5} & \textbf{R@10} & \textbf{MRR}\\
\midrule
\multicolumn{6}{l}{\textit{Test}}\\
BM25 & 62.8 & 72.7 & 76.2 & 81.1 & 0.689\\
Dense (e5-base) & \textbf{66.2} & \textbf{79.1} & \textbf{82.3} & \textbf{86.6} & \textbf{0.735}\\
Hybrid & 66.1 & 76.9 & 80.4 & 84.8 & 0.726\\
Hybrid + rerank & 62.3 & 76.3 & 79.9 & 84.1 & 0.701\\
\midrule
\multicolumn{6}{l}{\textit{Dev}}\\
BM25 & 65.1 & 76.3 & 79.9 & 83.2 & 0.716\\
Dense (e5-base) & 67.1 & \textbf{80.4} & \textbf{84.0} & \textbf{88.7} & 0.746\\
Hybrid & \textbf{68.9} & 79.8 & 83.1 & 86.7 & \textbf{0.753}\\
Hybrid + rerank & 64.1 & 78.9 & 82.9 & 87.9 & 0.725\\
\bottomrule
\end{tabular}
\end{table}

\subsection{Where the loss comes from}
With the same prompt and model version, moving from the gold passage to retrieved passages costs 7.1 accuracy points for DeepSeek-V3 at $k{=}7$ (92.93\,$\rightarrow$\,85.86) and 13.3 points for GPT-4o-mini (94.82\,$\rightarrow$\,81.57). On dev, DeepSeek-V3's accuracy barely depends on the retriever (87.3--87.9\% for reranked, hybrid, and dense top-3) but rises with the number of passages, from 84.5\% at $k{=}1$ to 89.0\% at $k{=}7$ (Fig.~\ref{fig:retrieval}b and Table~\ref{tab:topk}). The benefit of more context is model-dependent, however. On test, moving from $k{=}3$ to $k{=}7$ helps DeepSeek-V3 (+1.0) but hurts GPT-4o-mini ($-1.9$), mostly through \lNEI\ (F1 0.74\,$\rightarrow$\,0.69), as additional loosely related passages invite a definite verdict. On the hard subset, all open-corpus configurations reach 79--82\%. Table~\ref{tab:ragclass} gives per-class F1 at $k{=}3$; \lNEI\ is the weakest class for both models.

\begin{table}[t]
\caption{Open-corpus ablation on dev (RAG+DeepSeek-V3 unless noted): accuracy, macro-F1, and per-class F1.}
\label{tab:topk}
\centering
\begin{tabular}{lccccc}
\toprule
\textbf{Setting} & \textbf{Acc.} & \textbf{F1} & \textbf{Sup.} & \textbf{Ref.} & \textbf{NEI}\\
\midrule
$k=1$, rerank & 84.45 & 84.22 & 0.90 & 0.84 & 0.78\\
$k=3$, rerank & 87.64 & 87.45 & 0.94 & 0.85 & 0.84\\
$k=5$, rerank & 87.94 & 87.64 & 0.94 & 0.86 & 0.83\\
$k=7$, rerank & \textbf{89.03} & \textbf{88.75} & 0.94 & 0.87 & 0.84\\
$k=3$, no rerank & 87.94 & 87.82 & 0.93 & 0.86 & 0.85\\
$k=3$, dense only & 87.34 & 87.23 & 0.93 & 0.85 & 0.84\\
\midrule
$k=3$, GPT-4o-mini & 82.15 & 81.23 & 0.91 & 0.81 & 0.72\\
\bottomrule
\end{tabular}
\end{table}

\begin{table}[t]
\caption{Open-corpus results ($k{=}3$) on the test split with per-class F1.}
\label{tab:ragclass}
\centering
\begin{tabular}{lccccc}
\toprule
\textbf{LLM} & \textbf{Acc.} & \textbf{F1} & \textbf{Sup.} & \textbf{Ref.} & \textbf{NEI}\\
\midrule
DeepSeek-V3 & 84.86 & 84.46 & 0.91 & 0.83 & 0.79\\
GPT-4o-mini & 83.47 & 82.59 & 0.92 & 0.82 & 0.74\\
\bottomrule
\end{tabular}
\end{table}

\subsection{NEI in the open corpus}\label{sec:openNEI}
\lNEI\ is defined relative to the paired passage, while the pipeline searches the whole corpus. The largest error group in the open-corpus setting is gold-\lNEI\ claims predicted \lRef\ (71 of 152 errors for DeepSeek-V3 at $k{=}3$), which may be model over-inference or genuine contradictions found in other articles. A manual check of 30 random cases found 9 in which a retrieved passage genuinely contradicts the claim about the same event, 17 in which the model over-infers, and 4 unclear cases. Open-corpus accuracy therefore slightly underestimates the pipeline on \lNEI, because passage-relative \lNEI\ labels are sometimes contradicted elsewhere in the corpus. Two model errors recur: treating a larger figure as contradicting a lower bound (``more than 1,500 billion'' against 6,700 billion; 4 cases), and predicting \lRef\ while the model's own explanation states that the information is missing (4 cases).

\subsection{Reliability for selective prediction}\label{sec:conf}
A verification system is more useful if it can flag the verdicts it is unsure about. We test whether combining three signals helps:
\begin{equation}
S = \alpha\, S_{\text{ret}} + \beta\, S_{\text{pred}} + \gamma\, S_{\text{cons}},
\end{equation}
where $S_{\text{ret}}$ is the sigmoid of the mean reranker logit of the top-3 passages, $S_{\text{pred}}$ is 1 if DeepSeek-V3 and GPT-4o-mini agree and 0.5 otherwise, and $S_{\text{cons}}$ is the cosine similarity between their explanations, encoded with multilingual-e5-base. The weights are chosen by a grid search on dev over all combinations with step 0.1, each weight at least 0.1 and summing to 1 (36 combinations), maximizing AUROC (selected: $\alpha=0.2$, $\beta=0.5$, $\gamma=0.3$). The design follows the intuition that a verdict is only as reliable as its evidence ($S_{\text{ret}}$), that agreement between independent models is a proxy for certainty \cite{kadavath2022language}, and that two consistent explanations indicate a stable judgment. This analysis uses the $k{=}3$ configuration, the only one for which both models were run on dev as well as test, which the weight search requires. We compare against each signal alone and against DeepSeek-V3's verbalized confidence \cite{tian-etal-2023-just,xiong2024can}, using AUROC, the area under the risk--coverage curve (AURC) \cite{geifman2017selective}, and the expected calibration error (ECE) \cite{naeini2015obtaining} and Brier score \cite{brier1950verification} after isotonic mapping fitted on dev.

\begin{table}[t]
\caption{Selective prediction for RAG+DeepSeek-V3 ($k{=}3$) on the test split.}
\label{tab:conf}
\centering
\begin{tabular}{lcccc}
\toprule
\textbf{Score} & \textbf{AUROC}$\uparrow$ & \textbf{AURC}$\downarrow$ & \textbf{ECE}$\downarrow$ & \textbf{Brier}$\downarrow$\\
\midrule
Verbalized confidence & \textbf{0.673} & 0.099 & 0.036 & 0.122\\
$S_{\text{ret}}$ only & 0.536 & 0.138 & \textbf{0.029} & 0.129\\
$S_{\text{pred}}$ only & 0.642 & 0.104 & 0.031 & \textbf{0.119}\\
$S_{\text{cons}}$ only & 0.638 & \textbf{0.098} & 0.030 & 0.126\\
Composite $S$ & 0.663 & \textbf{0.098} & 0.034 & 0.120\\
\bottomrule
\end{tabular}
\end{table}

\begin{table}[t]
\caption{RAG+DeepSeek-V3 ($k{=}3$) test accuracy by tercile of the composite reliability score.}
\label{tab:tiers}
\centering
\begin{tabular}{lcc}
\toprule
\textbf{Tercile of $S$} & \textbf{$n$} & \textbf{Accuracy (\%)}\\
\midrule
High & 335 & 89.6\\
Medium & 334 & 90.1\\
Low & 335 & 74.9\\
\bottomrule
\end{tabular}
\end{table}

The composite score does not outperform the simplest baseline (Table~\ref{tab:conf}): its AUROC (0.663) is slightly below that of verbalized confidence (0.673). A paired bootstrap over test items (2,000 resamples) gives a difference of $-0.009$ (95\% CI $[-0.068, +0.048]$, $p = 0.73$), so the two are statistically indistinguishable, and the composite brings no measurable gain for two LLM calls per claim. Retrieval quality alone is close to chance (0.536). Splitting test claims into terciles of $S$ (Table~\ref{tab:tiers}) isolates a low-reliability third with 74.9\% accuracy, but the high and medium tiers are indistinguishable (89.6\% and 90.1\%). Composite reliability scores of this kind are therefore useful at most to prioritize the least reliable third for review, and we do not recommend them over asking the model.

\subsection{Error analysis}\label{sec:errors}
\begin{figure}[t]
\centering
\includegraphics[width=0.48\textwidth]{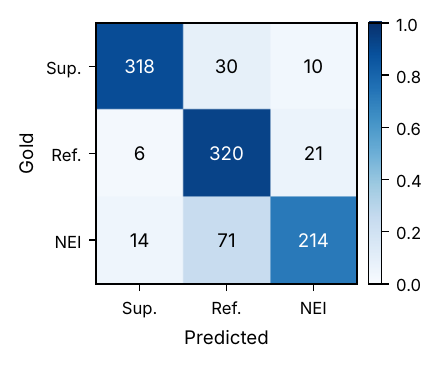}
\caption{Confusion matrix of RAG+DeepSeek-V3 at $k{=}3$ on the test split (rows: gold label; shading: row-normalized). The largest error cell is gold \lNEI\ predicted \lRef.}
\label{fig:confusion}
\end{figure}

To match the reliability analysis, we analyze the 152 test errors of RAG+DeepSeek-V3 at $k{=}3$ (Fig.~\ref{fig:confusion}). \lNEI\ recall is 71.6\%, against 88.8\% for \lSup\ and 92.2\% for \lRef, and \lNEI\ claims pushed to a definite label account for 85 errors (71 \lRef, 14 \lSup). In 78 errors (51\%), none of the top-3 passages contains the source passage, so half of the errors are retrieval failures. Three further patterns recur (Table~\ref{tab:errexamples}): applying evidence of the wrong scope (e.g., a provision of the Labor Code to a claim about the Law on Public Employees); accepting a claim because its headline figure matches while an added detail, such as a completion year, is unsupported; and failing numerical comparisons between ranges, for example predicting \lNEI\ instead of \lRef\ when the evidence forecasts 14--15\% and the claim states 18--20\%.

\begin{table}[t]
\caption{Representative errors of RAG+DeepSeek-V3, drawn from the dev and test splits.}
\label{tab:errexamples}
\centering
\small
\begin{tabular}{@{}>{\raggedright\arraybackslash}p{0.14\textwidth}>{\raggedright\arraybackslash}p{0.29\textwidth}>{\raggedright\arraybackslash}p{0.10\textwidth}>{\raggedright\arraybackslash}p{0.36\textwidth}@{}}
\toprule
\textbf{Pattern} & \textbf{Claim (translated)} & \textbf{Gold / Pred.} & \textbf{Explanation}\\
\midrule
Retrieval failure & ``Official monthly import--export turnover by main commodity was compiled from 2015 to 2018.'' & \textsc{Ref.} / \lNEI & Retrieved passages cover only 2010--2013 and 2025. Without evidence for the claimed period, the model returns \lNEI; the error originates in retrieval.\\
\midrule
Wrong-scope evidence & ``Under the new Law on Public Employees, the minimum overtime pay for public employees on regular days is 150\% of the base salary.'' & \lNEI / \textsc{Ref.} & The retrieved passage quotes Article 98 of the 2019 Labor Code (overtime of at least 150\% of the actual wage), a different law. The model uses it to refute the claim instead of recognizing that no relevant evidence was found.\\
\midrule
Unsupported detail & ``The North--South high-speed railway is expected to be completed by 2035 with a total investment of \$67 billion.'' & \lNEI / \textsc{Sup.} & The gold evidence gives only a preliminary \$67B estimate; the 2035 completion date is not stated. The model accepts the claim because its headline figure matches.\\
\midrule
Numerical comparison & ``At the `Unlocking Wealth' forum, experts forecast that credit growth and listed-company profits will return to double digits, 18--20\%, in 2024.'' & \textsc{Ref.} / \lNEI & The evidence forecasts 14--15\%. Refuting the claim requires comparing the two ranges; the model does not and defaults to \lNEI.\\
\bottomrule
\end{tabular}
\end{table}

\begin{figure}[H]
\centering
\includegraphics[width=0.7\textwidth]{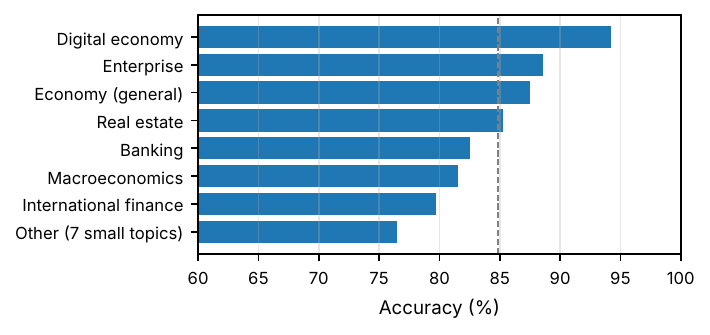}
\caption{RAG+DeepSeek-V3 ($k{=}3$) test accuracy by topic category; the dashed line marks overall accuracy (84.9\%). Topics with fewer than 50 test items are pooled into ``Other''.}
\label{fig:topicacc}
\end{figure}

By topic (Fig.~\ref{fig:topicacc}), accuracy is lowest for International Finance (79.7\%), where the Vietnamese corpus covers foreign institutions poorly, and Macroeconomics (81.5\%), and highest for the Digital Economy (94.2\%).

%% =====================================================================
\section{Conclusion and Future Work}\label{sec:conclusion}

We introduced ViFinFactCheck, a benchmark for verifying Vietnamese economic and financial claims against evidence from financial news and official statistical and monetary sources. It consists of a label-controlled split of 10,034 pairs, an explicit numeric labeling convention, and two blind human re-annotations (inter-annotator $\kappa = 0.84$) that estimate a label error rate of at least 4.5\%. With gold evidence, the strongest encoders and prompted LLMs reach 92.7--95.2\% accuracy, and the top encoders are statistically indistinguishable. A claim-only model reaches 77\%, and on the items it fails, fine-tuned encoders drop to 67--81\% while the three construction-independent LLMs keep 84--87\%. In the open-corpus setting, retrieval costs 7--13 accuracy points, dense retrieval alone beats fusion and reranking, more retrieved context helps one model but hurts another, and a composite reliability score does not beat verbalized confidence. On 286 naturally occurring claims, macro-F1 falls to 54--58 for encoders and 61--76 for LLMs.

These results carry three lessons beyond this dataset. First, label-controlled generation yields a balanced and precisely targeted benchmark, but it leaves a stylistic signature that fine-tuned models exploit; accuracy on the full split alone overstates evidence-based reasoning, so LLM-built benchmarks should ship with a claim-only baseline, a hard subset, and, where possible, a set of naturally occurring claims; on ours, every model loses 17--40 macro-F1 points. Second, how a model took part in construction matters more than whether it did: the LLM that verified the labels reproduces its own construction-time labels and should not be ranked on the benchmark, whereas the generator showed no advantage. Third, in the open-corpus setting the bottlenecks are retrieval and \lNEI: half of the errors are retrieval misses, and most of the rest push \lNEI\ claims, especially those that keep correct figures while adding an unsupported causal clause, to a definite verdict. Better Vietnamese financial retrieval, and prompts or training that make models more willing to abstain, are therefore more promising than larger verifiers.

Future work includes a larger set of naturally occurring claims, with evidence from the same reporting period and adjudicated disagreements, and training data that brings models closer to it; extending the corpus with listed-company disclosures and international reports on Vietnam; multi-hop claims that combine several reports; time-stamped claims and evidence for temporal verification; retrieval over a financial entity graph; fine-tuning a smaller open generator on the training split to reduce cost; and confidence estimates calibrated per topic.

%% =====================================================================
\section*{Limitations}\label{sec:limitations}

The main split is built by label-controlled generation with a single LLM (DeepSeek-V3). We complement it with a small set of naturally occurring claims (286 pairs, $\kappa = 0.59$; Section~\ref{sec:real}), on which models score lower, and a larger set of such claims is a natural next step. Label quality was estimated on a sample of 200 test pairs labeled by two annotators; independent annotation of more pairs would further strengthen the gold labels. The corpus draws mainly on one outlet (CafeF), provides short prose evidence, and runs to February 2026, so other sources, tables, and later periods remain to be covered; \lNEI\ is defined relative to the paired passage. LLM results are single temperature-0 runs through an API, and the served model may be updated. Evidence passages are not redistributed for copyright reasons, and users can retrieve them from the released source URLs.

%% =====================================================================
% \section*{Acknowledgement}
% This research is funded by Vietnam National University HoChiMinh City (VNU-HCM) under grant number NCM2025-26-02.

% \section*{Funding Declaration}
% This research is funded by Vietnam National University HoChiMinh City (VNU-HCM) under grant number NCM2025-26-02.

% \section*{Data Availability}

% Data will be made available on reasonable request.

\section*{CRediT Authorship Contribution Statement}
\noindent\textbf{Tung Minh Tran:} Conceptualization; Data Curation; Formal Analysis; Investigation; Methodology; Validation; Visualization; Writing -- Original Draft.

\noindent\textbf{Tin Van Huynh:} Conceptualization; Data Curation; Formal Analysis; Investigation; Validation; Supervision; Writing -- Review \& Editing.

\noindent\textbf{Kiet Van Nguyen:} Conceptualization; Formal Analysis; Investigation; Methodology; Validation; Supervision; Writing -- Review \& Editing.

\noindent\textbf{Ngan Luu-Thuy Nguyen:} Conceptualization; Formal Analysis; Investigation; Methodology; Validation; Supervision; Writing -- Review \& Editing.

\section*{Declaration of Competing Interest}
The authors declare that they have no known competing financial interests or personal relationships that could have appeared to influence the work reported in this article.

%% =====================================================================
\begin{appendices}

\section{Annotation Guidelines}\label{app:guidelines}

These guidelines were used by both annotators for the blind re-annotation of the test sample (Section~\ref{sec:human}). The annotation tool showed one claim--evidence pair at a time in random order, hid all existing labels, and saved each decision immediately; a free-text note field recorded uncertain cases.

\paragraph{Labels.}
\lSup: every factual component of the claim (figures, entities, periods, relations) is stated in or directly entailed by the evidence. \lRef: at least one component contradicts the evidence. \lNEI: no component is contradicted, but at least one is not addressed by the evidence. This includes added causes, forecasts presented as outcomes, and narrower scopes or other periods. If a claim both contradicts the evidence and adds unaddressed content, the label is \lRef.

\paragraph{Numbers.}
\begin{itemize}[leftmargin=*,itemsep=1pt,topsep=3pt]
\item An exact or reported-precision match agrees.
\item A rounded value agrees only if the claim marks it as approximate (\textit{khoảng} ``about'', \textit{gần} ``nearly'', \textit{hơn} ``over'', \textit{xấp xỉ} ``approximately'') and the direction of the hedge is consistent with the evidence (e.g., ``over 7\%'' agrees with 7.09\%; ``nearly 7\%'' does not).
\item An unhedged figure that differs beyond rounding contradicts.
\item Percent change and percentage-point change are not interchangeable.
\item A range agrees only if the evidence value lies inside it; two disjoint ranges contradict.
\item Forecasts, targets, and plans do not support claims stated as achieved outcomes; such claims are \lNEI\ unless the outcome is reported.
\item Units and currencies must match after any conversion stated in the evidence; conversions not stated in the evidence make the claim \lNEI.
\end{itemize}

\paragraph{Lists and counts.}
A list in the evidence is treated as exhaustive only if the evidence states its size or completeness (e.g., ``the committee has seven members''). Otherwise, an entity or count missing from the list makes the claim \lNEI, not \lRef.

\section{Prompts}\label{app:prompts}

Prompts are in Vietnamese, and we reproduce them verbatim, each followed by an English translation for the reader. The three label-specific generation prompts are released with the code.

\paragraph{Guideline prompt.} System message; also used for blind re-labeling by GPT-4o-mini. The user message is \texttt{Claim: \{claim\}\textbackslash nEvidence: \{evidence\}}.
\begin{framed}
\small
Bạn là chuyên gia kiểm chứng thông tin tài chính tiếng Việt.\\[2pt]
NHIỆM VỤ: Đọc cặp (claim, evidence) và gán 1 trong 3 nhãn sau:\\[2pt]
ĐỊNH NGHĨA:\\
- Supported: Claim ĐÚNG — evidence xác nhận trực tiếp hoặc gián tiếp. Số liệu, tên, thời gian trong claim khớp với evidence.\\
- Refuted: Claim SAI — evidence bác bỏ. Có ít nhất 1 thông tin sai lệch (số liệu khác, thời gian sai, tên sai, thứ hạng sai).\\
- NEI: Không đủ thông tin — evidence không đề cập đến nội dung claim, hoặc thiếu dữ liệu để kết luận đúng/sai.\\[2pt]
VÍ DỤ:\\
Claim: ``Năm 2024, GDP Việt Nam tăng 7,09\%''\\
Evidence: ``Tổng cục Thống kê cho biết GDP năm 2024 tăng 7,09\%, vượt mục tiêu 6-6,5\%''\\
$\rightarrow$ Supported\\[2pt]
Claim: ``Vietcombank nộp thuế 5.000 tỷ năm 2024''\\
Evidence: ``Vietcombank nộp thuế hơn 8.000 tỷ đồng năm 2024, nhiều nhất ngành''\\
$\rightarrow$ Refuted\\[2pt]
Claim: ``VN-Index đạt 2.500 điểm cuối năm 2025''\\
Evidence: ``Thị trường chứng khoán ghi nhận thanh khoản tăng mạnh trong quý 3''\\
$\rightarrow$ NEI\\[2pt]
LƯU Ý QUAN TRỌNG:\\
- Chỉ dựa vào thông tin trong evidence — không dùng kiến thức bên ngoài\\
- Nếu claim đúng một phần nhưng có số liệu sai $\rightarrow$ Refuted\\
- Nếu evidence không đề cập trực tiếp $\rightarrow$ NEI (dù claim có vẻ đúng)\\[2pt]
Chỉ trả về 1 từ duy nhất: Supported / Refuted / NEI
\end{framed}
\noindent\textit{English translation (for the reader; the Vietnamese version above was used in all experiments):}
\begin{framed}
\small
You are an expert in verifying Vietnamese financial information.\\[2pt]
TASK: Read the (claim, evidence) pair and assign one of the following 3 labels:\\[2pt]
DEFINITIONS:\\
- Supported: The claim is TRUE --- the evidence confirms it directly or indirectly. The figures, names, and dates in the claim match the evidence.\\
- Refuted: The claim is FALSE --- the evidence contradicts it. At least one piece of information is wrong (a different figure, wrong date, wrong name, wrong ranking).\\
- NEI: Not enough information --- the evidence does not mention the content of the claim, or lacks the data to decide whether it is true or false.\\[2pt]
EXAMPLES:\\
Claim: ``In 2024, Vietnam's GDP grew by 7.09\%''\\
Evidence: ``The General Statistics Office reported that GDP in 2024 grew by 7.09\%, exceeding the 6--6.5\% target''\\
$\rightarrow$ Supported\\[2pt]
Claim: ``Vietcombank paid 5,000 billion in taxes in 2024''\\
Evidence: ``Vietcombank paid more than 8,000 billion VND in taxes in 2024, the most in the sector''\\
$\rightarrow$ Refuted\\[2pt]
Claim: ``The VN-Index reached 2,500 points at the end of 2025''\\
Evidence: ``The stock market recorded a sharp increase in liquidity in the third quarter''\\
$\rightarrow$ NEI\\[2pt]
IMPORTANT NOTES:\\
- Rely only on the information in the evidence --- do not use outside knowledge\\
- If the claim is partly correct but contains a wrong figure $\rightarrow$ Refuted\\
- If the evidence does not mention it directly $\rightarrow$ NEI (even if the claim seems true)\\[2pt]
Return only a single word: Supported / Refuted / NEI
\end{framed}

\paragraph{3-shot prompt.} System message:
\begin{framed}
\small
Bạn là chuyên gia kiểm chứng thông tin kinh tế - tài chính Việt Nam.\\
Nhiệm vụ: Phân loại quan hệ giữa tuyên bố và bằng chứng thành 1 trong 3 nhãn:\\
- Supported: Bằng chứng xác nhận tuyên bố là đúng\\
- Refuted: Bằng chứng mâu thuẫn với tuyên bố\\
- NEI: Không đủ thông tin để kết luận\\[2pt]
Chỉ trả lời đúng 1 từ: Supported, Refuted, hoặc NEI. Không giải thích thêm.
\end{framed}
\noindent\textit{English translation:}
\begin{framed}
\small
You are an expert in verifying Vietnamese economic and financial information.\\
Task: Classify the relation between the claim and the evidence into one of 3 labels:\\
- Supported: The evidence confirms that the claim is true\\
- Refuted: The evidence contradicts the claim\\
- NEI: Not enough information to decide\\[2pt]
Answer with exactly 1 word: Supported, Refuted, or NEI. Do not add any explanation.
\end{framed}
The user message contains three demonstrations (the first training example of each label), each formatted as \texttt{Ví dụ $i$: Tuyên bố: \ldots\ Bằng chứng: \ldots\ Nhãn: \ldots}\ (``Example $i$: Claim: \ldots\ Evidence: \ldots\ Label: \ldots''), followed by \texttt{Bây giờ hãy phân loại: Tuyên bố: \{claim\} Bằng chứng: \{evidence\} Nhãn:}\ (``Now classify: Claim: \ldots\ Evidence: \ldots\ Label:'').

\paragraph{Open-corpus prompt.} The guideline prompt above with its last line replaced by an instruction to return only \texttt{\{"label": ..., "explanation": "1--2 sentences in Vietnamese", "confidence": integer 0--100\}}. The user message lists the retrieved passages as \texttt{[1] \ldots\ [k]}. The same prompt with the gold passage as \texttt{[1]} gives the gold-evidence reference in Section~\ref{sec:rag}.

\section{Performance by Claim Type}\label{app:claimtype}
Table~\ref{tab:claimtype} reports test F1 by claim type for three fine-tuned encoders from a preliminary single-seed run, which we report for completeness. DeBERTa-v3 has the narrowest spread across types. XLM-R is weakest on Statistical claims and PhoBERT on Temporal claims. Differences of this size are within the seed variance observed above, so we do not draw conclusions about claim types from them.

\begin{table}[t]
\caption{Test F1 (\%) by claim type for PhoBERT-base-v2, XLM-R-base, and DeBERTa-v3-base (single preliminary run).}
\label{tab:claimtype}
\centering
\begin{tabular}{lccc}
\toprule
\textbf{Claim type} & \textbf{PhoBERT} & \textbf{XLM-R} & \textbf{DeBERTa}\\
\midrule
Comparison & 94.54 & 93.68 & 93.96\\
Statistical & 90.65 & 88.51 & 93.99\\
Causal & 90.36 & 92.41 & 91.06\\
Temporal & 89.47 & 92.78 & 94.25\\
Other & 90.89 & 90.86 & 95.63\\
\bottomrule
\end{tabular}
\end{table}

\section{Prototype System}\label{app:prototype}
To check that the pipeline runs end to end, we built a web prototype. A FastAPI backend exposes a \texttt{POST /verify} endpoint and processes a request in six steps: (1) the claim arrives as a JSON payload \texttt{\{"claim": ...\}} and is validated with a Pydantic schema; (2) BM25 and dense search run in parallel and their normalized scores are fused to select 20 chunks; (3) the cross-encoder reranks them and keeps the top three; (4) the claim and passages are sent in parallel to DeepSeek-V3 and GPT-4o-mini, each returning a label and a Vietnamese explanation, and the final label is DeepSeek-V3's; (5) the reliability components $S_{\text{ret}}$, $S_{\text{pred}}$, and $S_{\text{cons}}$ and their combination are computed; and (6) the response returns the label, the explanation, all score components, and up to three evidence passages with their source and publication date, so that users can trace each verdict to its evidence. The web interface shows the verdict, the reliability components, and the cited passages. Mean latency is about 11\,s per claim, dominated by the two LLM calls.

\end{appendices}

\bibliography{sn-bibliography}

\end{document}